\documentclass[twocolumn,final]{elsarticle}
\usepackage{medima}
\makeatletter
\def\@journalheader{Medical Image Analysis 90 (2023) 102944}
\makeatother
\verso{X. Li et al.}
\usepackage{framed,multirow}
\usepackage{subfigure}
\usepackage{cite}
\usepackage{graphicx}
\usepackage{textcomp}
\usepackage{subfigure}
\usepackage{blindtext}
\usepackage[namelimits]{amsmath} %数学公式
\usepackage{amssymb}             %数学公式
\usepackage{amsfonts}            %数学字体
\usepackage{XCharter}
\usepackage[charter,vvarbb]{newtxmath}
\usepackage{mathrsfs}            %数学花体
\usepackage{booktabs}
\usepackage{adjustbox}
\usepackage{multirow}
\usepackage{soul}
\usepackage{microtype}
\usepackage[colorlinks=true,linkcolor=blue,citecolor=teal,urlcolor=blue]{hyperref}
\usepackage{xurl}
\journal{Medical Image Analysis}

\begin{document}

\year=2023
\makeatletter
\renewcommand\normalsize{\@setfontsize\normalsize{8}{10.32}}
\renewcommand\small{\@setfontsize\small{7.2}{9.1}}
\renewcommand\footnotesize{\@setfontsize\footnotesize{6.38}{8.0}}
\renewcommand\scriptsize{\@setfontsize\scriptsize{5.6}{6.8}}
\renewcommand\large{\@setfontsize\large{10.56}{13.0}}
\renewcommand\Large{\@setfontsize\Large{13.45}{16.1}}
\renewcommand\LARGE{\@setfontsize\LARGE{15.0}{18.0}}
\makeatother
\normalsize

\begin{frontmatter}
\title{Ambiguity-aware breast tumor cellularity estimation via self-ensemble label distribution learning}


\author[mymainaddress]{Xiangyu Li}
\author[mymainaddress]{Xinjie Liang}
\author[mymainaddress]{Gongning Luo\corref{corr}}
\ead{luogongning@hit.edu.cn}

\author[mysecondaddress]{Wei Wang\corref{corr}}
\ead{wangwei2019@hit.edu.cn}
\author[mymainaddress]{Kuanquan Wang}
%\author[mymainaddress]{Kuanquan Wang\corref{mycorrespondingauthor}}
%\ead{wangkq@hit.edu.cn}
\author[mythirdaddress]{Shuo Li\corref{corr}}
\ead{slishuo@gmail.com}

%\cortext[mycorrespondingauthor2]{Corresponding author}

\address[mymainaddress]{School of Computer Science and Technology, Harbin Institute of Technology, Harbin, China.}
\address[mysecondaddress]{School of Computer Science and Technology, Harbin Institute of Technology, Shenzhen, China.}
\address[mythirdaddress]{Department of Biomedical Engineering, Case Western Reserve University, Cleveland, OH 44106 USA}
\cortext[corr]{Corresponding authors.}

\received{23 November 2022}
\finalform{8 June 2023}
\accepted{29 August 2023}
\availableonline{3 September 2023}

\begin{abstract}
%difficult to incorporate task-relevant priors into the label distribution generation process	
In this work, we address the task of tumor cellularity (TC) estimation with a novel framework based on the label distribution learning (LDL) paradigm. We propose a self-ensemble label distribution learning framework (SLDL) to resolve the challenges of existing LDL-based methods, including difficulties for inter-rater ambiguity exploitation, proper and flexible label distribution generation, and accurate TC value recovery. The proposed SLDL makes four main contributions which have been demonstrated to be quite effective in numerous experiments. First, we propose an expertness-aware conditional VAE for diversified single-rater modeling and an attention-based multi-rater fusion strategy that enables effective inter-rater ambiguity exploitation. Second, we propose a template-based label distribution generation method that is tailored for the TC estimation task and constructs label distributions based on the annotation priors. Third, we propose a novel restricted distribution loss, significantly improving the TC value estimation by effectively regularizing the learning with unimodal loss and regression loss. Fourth, to the best of our knowledge, we are the first to simultaneously leverage inter-rater and intra-rater variability to address the label ambiguity issue in the breast tumor cellularity estimation tasks. The experimental results on the public BreastPathQ dataset demonstrate that the SLDL outperforms the existing methods by a large margin and achieves new state-of-the-art results in the TC estimation task. The code will be available from https://github.com/PerceptionComputingLab/ULTRA.

\end{abstract}
% not change yet


\end{frontmatter}

\section{Introduction}

\label{sec:introduction}

\begin{figure*}
	\centering
	\includegraphics[height=6.24cm,width=16cm]{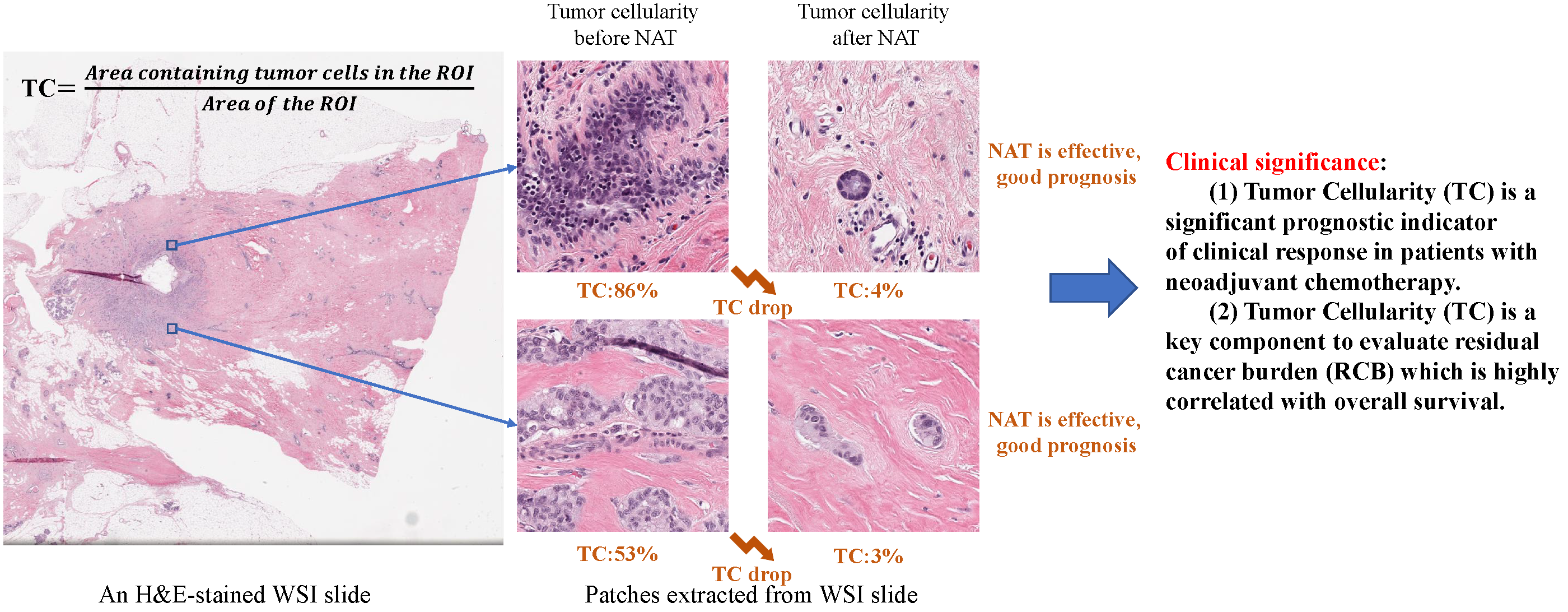}
	\caption[]{The clinical significance of the tumor cellularity (TC) for predicting the prognosis of neoadjuvant therapy (NAT) and evaluating the residual cancer burden (RCB) on breast cancer patients.} 
	\label{fig:tc_intro}
\end{figure*}

Automatic and accurate estimation of breast tumor cellularity (TC, Fig. \ref{fig:tc_intro}) is significant for the diagnosis and prognosis of breast cancer patients \citep{akbar2018determining, rakhlin2019breast}. Tumor cellularity, which represents the percentage of invasive tumors in the tumor bed, has been widely used to quantify the response of breast cancer to neoadjuvant therapy (NAT)\citep{rajan2004change, kumar2014study, park2016pathologic}. 
Besides, TC is also a significant indicator of the residual cancer burden (RCB), which predicts cancer recurrence and patients' survival\citep{symmans2007measurement}. In the current clinical practice, TC is estimated by the pathologists on hematoxylin and eosin (H\&E)-stained slides, which is rather time-consuming and suffers from inter-rater and intra-rater variability\citep{smits2014estimation}. Therefore, it is highly desirable to develop automatic and reliable methods for TC estimation. 

\begin{figure*}
	\centering
	\includegraphics[height=7.66cm,width=16cm]{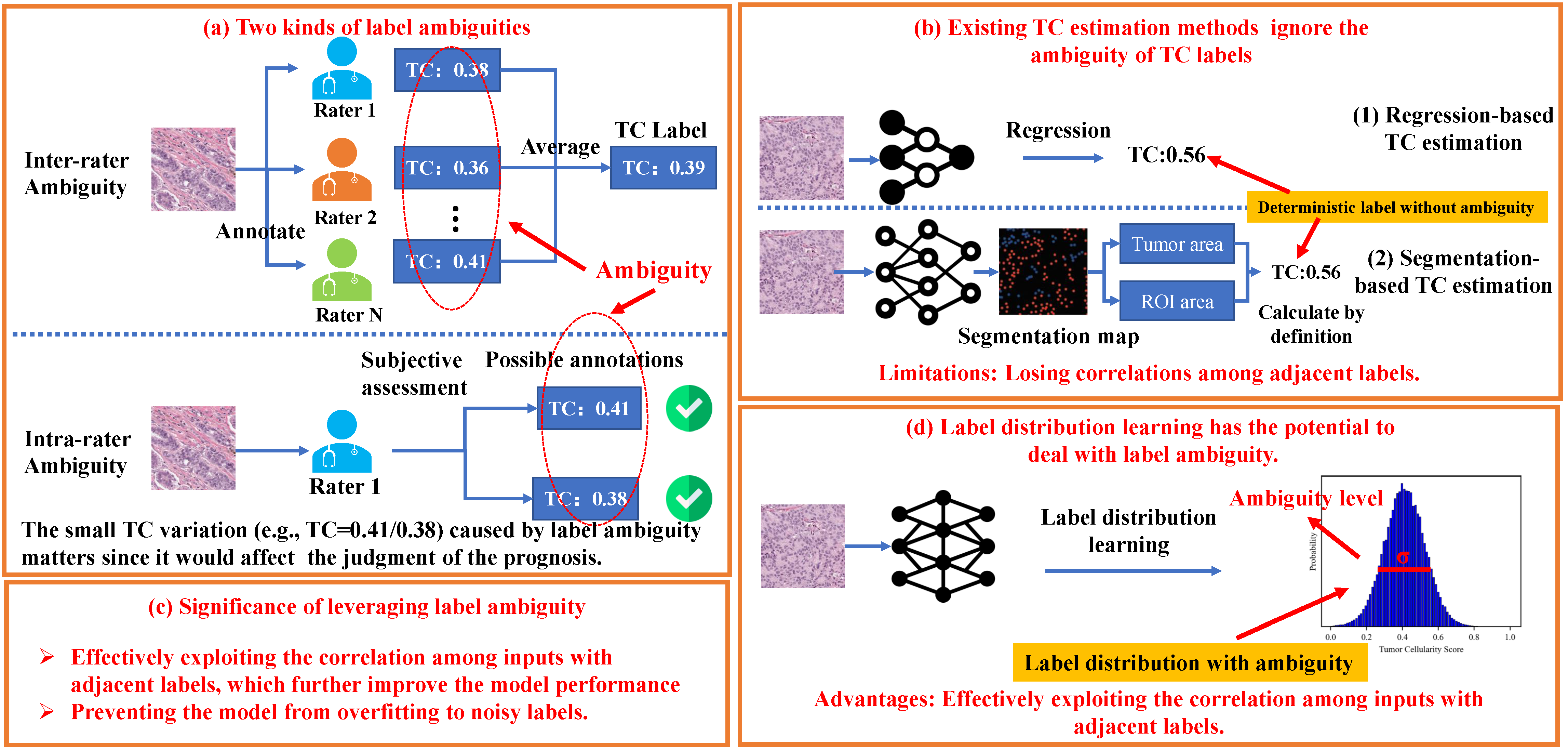}
	\caption[]{Label distribution learning has the potential to 
		resolve two kinds of label ambiguities, which usually ignores in existing TC estimation methods. (a) Different kinds of label ambiguity in TC estimation task. (b) The ignorance of label ambiguity for existing TC estimation methods. (c) The significance of leveraging label ambiguity. (d) Label distribution learning has the potential to resolve both kinds of label ambiguities.} 
	\label{fig:ambiguity}
\end{figure*}

However, existing TC estimation methods \citep{peikari2017automatic, akbar2019automated, rakhlin2019breast, akbar2018determining} usually ignore the intrinsic ambiguity of TC labels (Fig \ref{fig:ambiguity} (a),(b)), which would lose important correlation information among inputs with adjacent labels and further hinder the performance improvement of TC estimation. 
The label ambiguity denotes the uncertainty of the human-annotated labels, which is caused by two sources of annotation variabilities in practice \citep{tang2020uncertainty, li2022ultra}: 
\textbf{(1) Ambiguity caused by inter-rater variability (Inter-rater Ambiguity).} Specifically, the TC labels are usually annotated by several pathologists, and the average scores are determined as the final TC labels. Hence, the variability of different annotators brings inherent ambiguity to the final TC labels. \textbf{(2) Ambiguity caused by intra-rater variability (Intra-rater Ambiguity).}
The annotation process of a single annotator would also introduce ambiguity in the final TC labels due to subjective assessment. By effectively exploiting the inherent TC label ambiguity, a model can capture significant correlations among inputs with adjacent labels. Therefore, it is significant to develop a robust model to resolve the ambiguity for TC estimation. 

Label distribution learning (LDL) \citep{geng2016label} is a popular machine learning paradigm that has the potential to resolve the abovementioned two kinds of label ambiguities. Although it has never been tried to solve the inter-rater ambiguity issue, it has been proven to be quite effective in resolving intra-rater ambiguity in many different computer vision tasks.\citep{yang2015deep, gao2017deep, yang2017joint, chen2021attention}. The LDL-based techniques exploit the intra-rater ambiguity by mapping each instance with a label distribution rather than a single label or multiple labels, significantly improving the performance in many different tasks.

\begin{figure*}
	\centering
	\includegraphics[height=13.925cm,width=17cm]{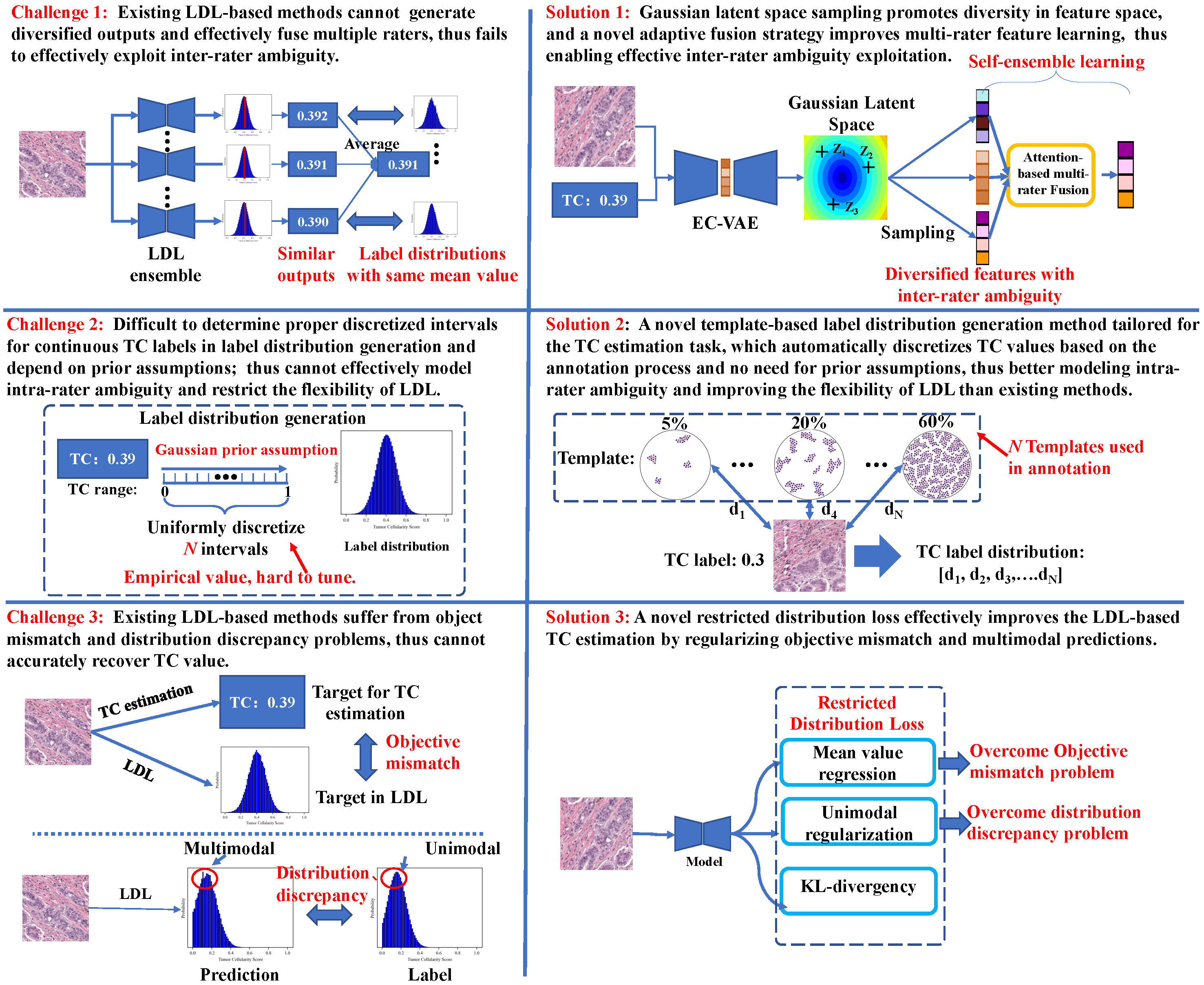}
	\caption[]{Challenges of existing LDL-based techniques for exploiting inter-rater and intra-rater ambiguities in TC estimation tasks and the solutions of our SLDL framework that improves the LDL paradigm and effectively leverages both kinds of label ambiguities.} 
	\label{fig:first_figure}
\end{figure*}

However, directly applying label distribution learning to resolve both intra-rater and inter-rater ambiguity in TC estimation tasks is challenging (Fig. \ref{fig:first_figure}) due to:  \textbf{(1) It is difficult to reproduce and exploit the inter-rater variability with diversified outputs by simply performing an ensemble of multiple label distribution learning, thus failing to effectively resolve inter-rater ambiguity.}  As is denoted before, the TC label is a single mean value averaged by multiple-raters for each instance. Therefore, it is necessary to reproduce such variability to solve inter-rater ambiguity. A straightforward method is to first generate multiple TC label distributions and then perform an ensemble of label distribution learning upon them. While it can produce plausible outputs in each label distribution learning branch, the outputs are not necessarily diverse because all the target distributions share the same mean value \citep{kohl2018probabilistic}. Moreover, it is also hard to effectively exploit predictions from multiple raters because of the variations of experience levels for different annotators. In fact, different raters usually have distinct experiences on TC assessment; some may be experts on this task, while some may be new raters. The variations in the expertness make it challenging to properly fuse multi-rater predictions. Therefore, it cannot effectively reproduce and exploit inter-rater variability and further resolve the inter-rater ambiguity. 
\textbf{(2) It is difficult to determine proper discretized intervals for continuous TC labels in label distribution generation, and the prior assumptions on distribution types restrict the flexibility of LDL.}
Existing LDL-based methods have to generate label distributions based on the given scalar label since the ground-truth label distribution is not available. They usually first quantize the possible label range into a complete and ordered label set, then calculate the description degree for the label set and finally constitute a label distribution based on specific prior assumptions on distribution type (e.g., Gaussian) \citep{gao2017deep}. The TC label quantization is usually determined by empirical selection. Therefore, it might not be easy to find the proper discretized intervals and further impede effectively modeling the intra-rater variability for TC estimation. Also, the restricted distribution type further prevents the model from effectively leveraging ambiguity in LDL. 
\textbf{(3) It is difficult to accurately recover TC values because of the objective mismatch and distribution discrepancy issue in existing LDL-based methods.} The targets of existing LDL-based methods are to achieve accurate TC label distributions, which is different from the target of TC estimation task (a single scalar value prediction). This objective mismatch would cause sub-optimal TC estimation results. Moreover, 
directly learning the TC label distribution by minimizing the KL-divergence loss would cause multimodal distribution, which is different from reality (TC label is a unimodal distribution). The distribution discrepancy problem further makes it challenging to precisely achieve TC estimation. 

In this work, we propose a novel self-ensemble label distribution learning framework (SLDL, Fig. \ref{fig:ultra}) that fully leverages two kinds of label ambiguities for TC estimation. The proposed Inter-rater Ambiguity Exploitation (IAE) effectively leverages the inter-rater ambiguity by sampling diverse features from a Gaussian latent space with a novel expertness-aware conditional VAE and effectively exploiting them with an attention-based fusion module in a self-ensemble manner. Moreover, the SLDL proposes a novel template-based label distribution generation (TLDG) method, which is tailored  for the TC estimation task based on the TC annotation process. The proposed TLDG automatically discretizes TC values according to the number of templates utilized in the TC annotation, which avoids the tuning of hyper-parameters for TC discretization.
In addition, it enables the generation of label distributions without prior assumptions on distribution type, thus more effectively modeling the intra-rater ambiguity than existing empirical-based label distribution generation methods. More importantly, the proposed Restricted Distribution Loss (RDL) significantly improves the LDL-based TC estimation by effectively regularizing the objective function in the training process with mean value regression and unimodal regularization.
The main contributions of our paper are four-fold:
\begin{itemize}
	
	\item The proposed IAE enables effective inter-rater ambiguity exploitation by sampling diverse features from a Gaussian latent space via a novel expertness-aware conditional VAE and combining them in a self-ensemble manner.
	
	\item The TLDG proposes a novel template-based label distribution generation method tailored  for the TC estimation task, which avoids the tuning of hyper-parameters for TC label discretization and relaxes the distribution type constraints, thus significantly improving the intra-rater ambiguity modeling and increasing the flexibility of LDL compared to existing label distribution generation methods.
	
	\item The RDL proposes a novel restricted distribution loss which significantly improves the TC estimation of existing LDL-based methods by effectively regularizing the learning with unimodal loss and regression loss. 
	
	\item To the best of our knowledge, the SLDL is the first work that simultaneously leverages the inter-rater and intra-rater ambiguity in breast tumor cellularity estimation task.
	
%	\item Our SLDL outperforms both segmentation-based and regression-based methods on the TC estimation task and achieved state-of-the-art results on the SPIE-AAPM-NCI BreastPathQ dataset.
\end{itemize}

We advance our preliminary attempt on LDL-based label ambiguity exploitation for the TC estimation task (\citep{li2022ultra}, 2022 MICCAI) in the following aspects: 

(1) A novel expertness-aware conditional VAE replaces a simple convolutional neural network for mimicking the single-rater annotation process, which significantly improves the diversity of the multi-rater modeling. 

(2) A new attention-based multi-rater fusion replaces the empirically-based weighted average for inter-rater ambiguity exploitation, which more effectively exploits the ambiguity among different raters.

(3) A novel template-based label distribution generation replaces the Gaussian distribution-based label distribution generation methods, which more effectively models the intra-rater ambiguity by avoiding the tuning of hyper-parameters for discretized TC value and enabling the generation of label distributions without prior assumptions. 

(4) A new restricted distribution loss replaces the simple KL-divergency loss, significantly improving the TC estimation by regularizing the unimodal property of predicted distributions and promoting the consistency of the targets for LDL and TC estimation.
\section{Related Work}
\subsection{Tumor Cellularity Assessment}
Automatic tumor cellularity assessment has achieved great success with the development of numerous machine-learning techniques in the past few years. They are mainly classified into two categories: segmentation-based and regression-based methods. For segmentation-based methods, Peikari et al. proposed to estimate tumor cellularity with the traditional machine learning method \citep{peikari2017automatic}. They first conducted nuclei segmentation and malignant epithelial figures classification, then performed cellularity estimation based on the malignant images. Similarly, Akbar et al. proposed to estimate tumor cellularity by measuring the proportion of malignant cells in the region of interest (ROI) \citep{akbar2019automated}. For regression-based methods, they intended to skip the intermediate segmentation step and directly regress the cellularity sore from histopathology imaging data. Rakhlin et al. performed TC estimation with a cellularity score regression method, which skipped the intermediate segmentation and achieved superior results \citep{rakhlin2019breast} . Akbar et al. proposed to regress tumor cellularity with ResNet\citep{he2016deep} directly. They trained a series of ResNet architectures to conduct regression tasks, and achieved better results than traditional machine learning methods \citep{akbar2018determining}. 
%Pei et al. also estimate the tumor cellularity with a one-stage regression method. Different from the former regression-based methods, they combined deep feature representation, tree boosting, and SVM methods with breast cancer histopathological slide patches \citep{pei2019direct}. 
%\citep{srinidhi2022self} regressed the tumor cellularity score in a self-supervised manner with a novel consistency training paradigm for histopathology image analysis. 

Although existing TC estimation methods have achieved excellent performance, they all ignore the intrinsic ambiguity of the TC labels caused by subjective assessment or multiple raters, which further restricts performance improvements. The proposed method effectively exploits label ambiguity and achieves superior performance.

\subsection{Learning with Ambiguity Label}
Learning with label ambiguity is significant in various computer vision tasks, such as age estimation, facial expression recognition, image classification, etc. Chen et al. proposed a novel matrix completion method to leverage label ambiguity by first converting the labeling problem as a matrix completion problem and then effectively regularizing the labeling matrix with the ambiguous label information \citep{chen2015matrix}. Rupprecht et al. transformed the traditional single-prediction model into a multiple-hypothesis prediction (MHP) model in various computer vision tasks \citep{rupprecht2017learning}. The proposed MHP effectively models the variability of the labels by producing multiple plausible hypotheses in the network. To leverage label ambiguity in synthetic aperture radar (SAR) image segmentation tasks, Wang et al. proposed Triplet Markov Fields Model, which adaptively generated ambiguity classes to model the label ambiguity between two classes \citep{wang2017unsupervised}.  Gong et al. proposed a novel module named Residual Context Graph (RCG), which combined fine-grained local features with a graph-based context \citep{gong2020towards}. Their method effectively resolves the label ambiguity problem in bone age assessment tasks by exploiting the hand bones’ overall growth pattern with a graph convolutional network. She et al. proposed a DMUE framework to resolve the label ambiguity issue in the facial expression recognition task. The proposed DMUE first modeled the ambiguous instance by mining its latent distributions and further estimated the ambiguity degree with pairwise relationships between samples \citep{she2021dive}. Rajeswar et al. proposed a multi-label Iterated Learning framework to address the label Ambiguity problem in image Classification tasks \citep{rajeswar2021multi}. They transformed the single-label classification problem into multi-label binary classification by leveraging rich supervisory signals from weak supervisions with iterated learning. Yang et al. proposed a novel plug-and-play Probabilistic Uncertainty Modeling method to model the semantic ambiguity of visual relationships in Scene graph generation tasks \citep{yang2021probabilistic}. Their method models each ambiguous region as a Gaussian distribution and takes the variance of the distribution as the uncertainty measurement. This uncertainty modeling strategy enhances the stochasticity of feature representation, further increasing the diversity of predictions. 

The above methods mainly leverage the intra-rater ambiguity. Few works ever consider inter-rater ambiguity, which is another important kind of label ambiguity. In this work, for the first time, the proposed SLDL simultaneously resolves intra-rater and inter-rater ambiguity in the TC estimation task, which more effectively modeled the ambiguous information and significantly improved the TC estimation performance.
\begin{figure*}
	\centering
	\includegraphics[height=8.348cm,width=16cm]{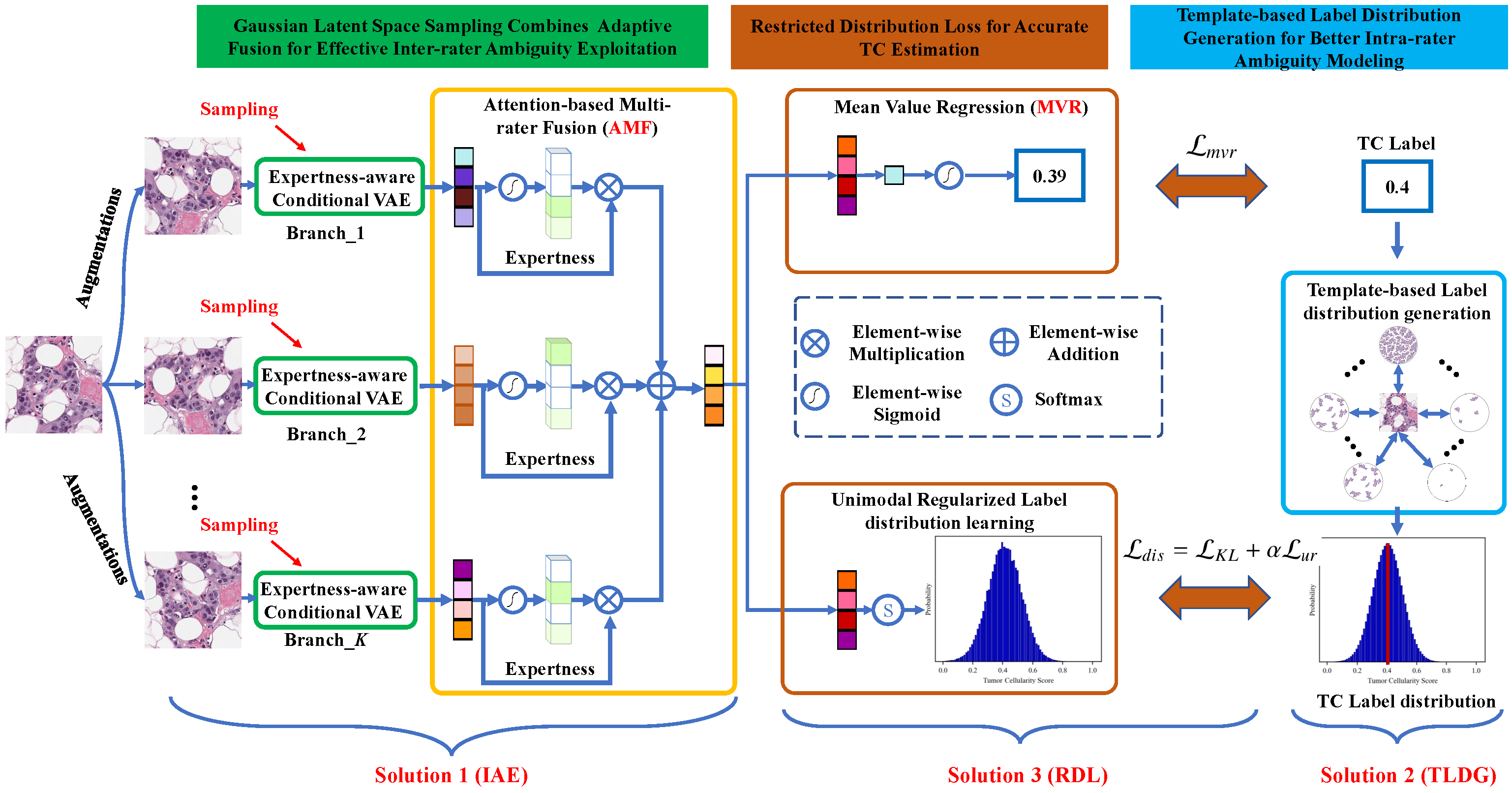}
	\caption[]{Our SLDL effectively resolves the inter-rater and intra-rater label ambiguity in tumor cellularity estimation tasks with the proposed innovations. The proposed IAE combined the expertness-aware conditional VAE with an attention-based multi-rater feature fusion module in a self-ensemble manner to mimic the annotation process of multiple raters, which effectively exploits inter-rater ambiguity.
	The proposed RDL significantly improves the TC estimation by proposing a mean value regression and a unimodal regularization loss. The proposed TLDG improves the inter-rater ambiguity modeling with a novel label distribution generation method  tailored for the TC estimation tasks.
} 
	\label{fig:ultra}
\end{figure*} 
\subsection{Label Distribution Learning}
Label distribution learning (LDL) is a popular method proposed to resolve label ambiguities in both single-label learning (SLL) and multi-label learning (MLL) architectures \citep{geng2016label}. The LDL paradigm maps each instance with a label distribution rather than a single label or multiple labels, significantly improving the performance in many tasks. Furthermore, to address the label ambiguity problems in convolutional neural networks, Gao et al. proposed a deep label distribution learning framework by converting discrete labels to label distributions and optimizing the network with a KL-divergence loss between the target and predicted distributions \citep{gao2017deep}. Recently, label distribution learning has been widely used in various computer vision tasks, including age estimation, emotion classification, etc. Yang et al. transformed the age estimation task into an age distribution learning task to resolve the uncertainties in age labels \citep{yang2015deep}. Similar to the age estimation task, Chen et al. conducted label distribution learning for bone age prediction, which fully leveraged the correlation between adjacent age labels and significantly improved the prediction performance \citep{chen2021attention}. Moreover, to solve the ambiguous issue in visual sentiment analysis tasks, Yang et al. performed label distribution learning and developed a multi-task framework by jointly optimizing classification and distribution prediction \citep{yang2017joint}. The experimental results demonstrate superior results compared to the state-of-the-art methods. Yi et al. proposed a Probabilistic End-to-end Noise Correction method, which utilized the label probability distribution to supervise network training \citep{yi2019probabilistic}. Unlike \citep{gao2017deep}, which adopted the constant label distributions and the Kullback-Leibler divergence to compute the network loss, the proposed method updated the label distribution in the back-propagation process and better corrected the label noise.

Although existing label distribution learning (LDL) methods have made significant progress in resolving intra-rater ambiguity, it is still challenging to effectively exploit inter-rater ambiguity. In addition, they construct label distributions by uniformly discretizing label ranges empirically, which might not be capable of effectively modeling intra-rater ambiguity in different tasks.
%usually transforms single label or multiple labels to that of label distributions based on specific prior assumptions, which would restrict the flexibility of model learning for exploiting label ambiguities. 
Moreover, existing label distribution learning usually optimizes the model by minimizing the KL-divergence between predicted and ground-truth label distributions. The simple KL divergence loss suffers from objective mismatch and distribution discrepancy problems in many different tasks. In this work, we extend the existing label distribution learning method in the TC estimation task by proposing a novel self-ensemble label distribution learning (SLDL) framework. The SLDL proposes a novel inter-rater ambiguity modeling method, a task-relevant label generation method, and a novel optimizing objection. The innovations proposed by the SLDL effectively model both inter-rater and intra-rater ambiguity and significantly improve model learning. 

\section{Methods}
The proposed SLDL (Fig. \ref{fig:ultra}) innovatively performs a novel self-ensemble label distribution learning framework for tumor cellularity estimation, effectively resolving the inter-rater and intra-rater ambiguities in TC estimation. Specifically, for the first time, we propose a novel expertness-aware conditional VAE and an attention-based multi-rater feature fusion module, and combine them in a self-ensemble manner to mimic the annotation process of multiple raters. The above modules effectively reproduce and exploit the inter-rater ambiguity. In addition, the proposed template-based label distribution generation (TLDG) innovatively takes tumor cellularity templates as the anchor points and constructs label distributions upon them. It automatically discretizes TC values based on the annotation and constructs label distributions without distribution type assumptions, thus better modeling intra-rater ambiguity and improving the flexibility of LDL than existing methods. Moreover, the RDL significantly improves the TC estimation by innovatively proposing a novel restricted distribution loss to effectively solve the objective mismatch and distribution discrepancy problem.
\subsection{Gaussian Latent Space Sampling Combines Adaptive Fusion for Effective Inter-rater Ambiguity Exploitation}\label{subsec:MBFF}
The proposed inter-rater ambiguity exploitation (IAE) innovatively promotes diversity in the output feature space by sampling from a Gaussian latent space generated by a novel expertness-aware conditional VAE. It then conducts adaptive feature fusion based on the proposed  
attention-based fusion method to fully leverage the variabilities. The proposed IAE further effectively combines the above two modules in a self-ensemble manner to mimic the annotation process of multiple raters, thus effectively exploiting the inter-rater ambiguity. Specifically, we first mimic the multi-rater annotation process with multiple branches in the framework, and each branch represents the annotation of a single rater. For a specific branch, a random augmentation is applied to the original image $I_{u}$, which models the visual discrepancy for different raters. $\hat{I}_{u,k}$ denotes the $u$-th image processed with augmentations at branch $k$. Then we design a novel expertness-aware conditional VAE (EC-VAE) to conduct diversified single-rater modeling based on the augmented image. Based on the diversified multi-rater features, we then combine them with the proposed attention-based multi-rater fusion in a self-ensemble manner. The detailed descriptions are as follows:
\begin{figure}
	\centering
	\includegraphics[height=7.143cm,width=8.8cm]{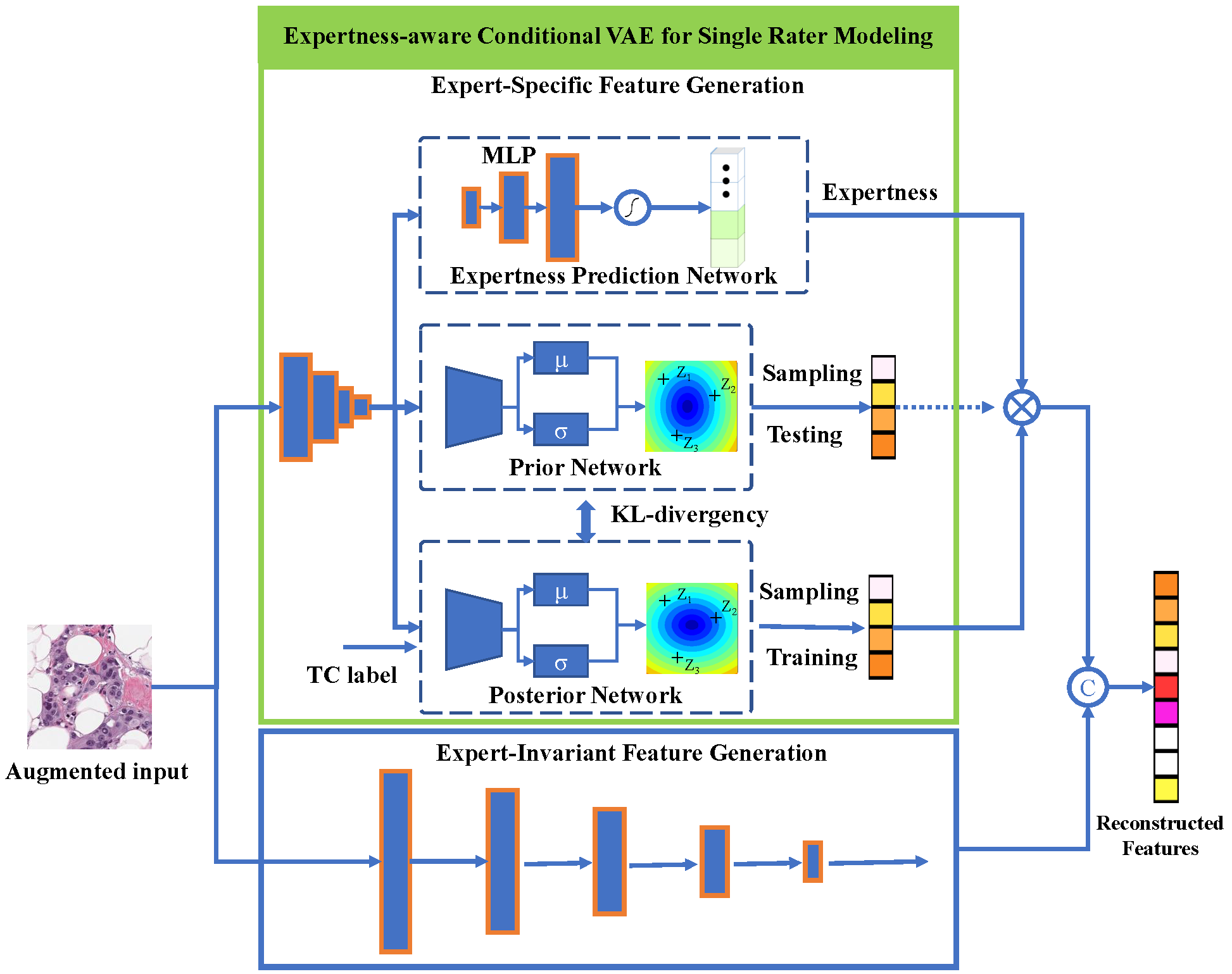}
	\caption[]{The proposed expertness-aware conditional VAE promotes the diversity for single-rater modeling by combining the features sampled from the latent space and the expertness generated from the expertness prediction network, thus enabling the model to effectively reproduce inter-rater variability without multiple labels for a single instance.}
	\label{fig:feature_distangling}
\end{figure}
\subsubsection{Expertness-aware Conditional VAE Promotes the Diversity for Single Rater Modeling}
The proposed Expertness-aware Conditional VAE (EC-VAE, Fig. \ref{fig:feature_distangling}) enables the model to effectively reproduce the inter-rater variability by performing diversified single-rater modeling. Specifically, we first disentangle the extracted features with two modules: the expert-invariant feature generation (EIFG) and the expert-specific feature generation (ESFG). The motivations for decoupling the features into expert-invariant and expert-specific ones are the observations of common knowledge shared by annotators and the differences among them.   
For the EIFG module, a convolutional neural network is proposed to extract common features shared by different raters when they annotate the given pathological image: 
\begin{equation}
f^{EI}_{u,k} =  \mathcal{F}_{EIFG}\left(\hat{I}_{u,k}; \epsilon\right)
\end{equation}
where  $\mathcal{F}_{EIFG}$ represents the expert-invariant feature extraction network. $f^{EI}_{u,k}$ denotes the shared feature maps at branch $k$, $\epsilon$ is the parameter of the EIFG. We utilized ResNet34 \citep{he2016deep} as the feature extraction network in our implementation. It is noted that all the EIFG module share parameters with each other since they share the common knowledge learned by different raters.

For the ESFG module, motivated by the Probabilistic U-Net \citep{kohl2018probabilistic}, we propose a novel expertness-aware conditional VAE (EC-VAE) to effectively construct expert-specific feature maps by sampling from a low-dimensional latent space. In practice, directly performing the traditional conditional VAE (CVAE) \citep{kingma2013auto, rezende2014stochastic} to reconstruct expert-specific feature maps is challenging for the lacking of expertness modeling and the diversity of different raters \citep{zhang2020uc}. To further increase the diversity for single-rater modeling, we design an expertness prediction network to predict the prior knowledge of the expertise level (i.e., expertness) and combine it with the features sampled from the latent space in an attention manner.

Specifically, in the proposed EC-VAE model, similar to the existing CVAE methods in \citep{kohl2018probabilistic, zhang2020uc, long2021probabilistic}, we design two networks (prior and posterior networks) to model the parameter distributions:

\textbf{Prior Network.} We define $P_\omega(\mathbf{z}_{u,k}|\hat{I}_{u,k})$ as the prior network which maps the input image $\hat{I}_{u,k}$ into a low-dimensional latent variable $\mathbf{z}_{u,k}\in \mathbb{R}^{M}$ ($M$ is the dimension of the latent space; we follow \citep{kohl2018probabilistic} and set $M=6$), $\omega$ is the learnable parameter of the prior network. In our implementation, the network is based on a CNN, and the prior latent space follows a Gaussian distribution $\mathcal{N}\left(\boldsymbol{\mu}_{\text {prior }}(\hat{I}_{u,k} ; \omega), \operatorname{diag}\left(\boldsymbol{\sigma}_{\text {prior }}(\hat{I}_{u,k} ; \omega)\right)\right)$. Based on the above settings, the latent variable $\mathbf{z}_{u,k}$
is randomly sampled from the prior probability distribution:
\begin{equation}\label{equ:prior}
\mathbf{z}_{u,k} \sim P(\mathbf{z}_{u,k} \mid \hat{I}_{u,k})=\mathcal{N}\left(\boldsymbol{\mu}_{\text {prior }}(\hat{I}_{u,k} ; \omega), \operatorname{diag}\left(\boldsymbol{\sigma}_{\text {prior }}(\hat{I}_{u,k} ; \omega)\right)\right)
\end{equation}

\textbf{Posterior Network.} We further define $Q_{\psi}(\mathbf{z}_{u,k}|\hat{I}_{u,k}, \mathbf{y_{u}})$ as the posterior network with the same framework as the prior network except for extra input of the TC label distributions $\mathbf{y_{u}}$. $\psi$ is parameter of the posterior network. Another CNN is designed to map the input data to a posterior Gaussian distribution $\mathcal{N}\left(\boldsymbol{\mu}_{\text {posterior}}(\hat{I}_{u,k} ; \psi), \operatorname{diag}\left(\boldsymbol{\sigma}_{\text {posterior}}(\hat{I}_{u,k} ; \psi)\right)\right)$. Based on the above settings, the latent variable $\mathbf{z}_{u,k}$
is randomly sampled from the posterior probability distribution:
\begin{equation}\label{equ:posterior}
\mathbf{z}_{u,k} \sim Q(\mathbf{z}_{u,k} \mid \hat{I}_{u,k}, \mathbf{y_{u}})=\mathcal{N}\left(\boldsymbol{\mu}_{\text {posterior}}(\hat{I}_{u,k} ; \psi), \operatorname{diag}\left(\boldsymbol{\sigma}_{\text {posterior}}(\hat{I}_{u,k} ; \psi)\right)\right)
\end{equation}

However, unlike existing CVAE methods, we further design an expertness prediction network to promote the diversity of expert-specific features.
For the expertness prediction network, we simply utilize an MLP and a Sigmoid activation function to model different expert-level for each annotator: $\mathbf{e_{u,k}}=Sigmoid(f_{epn}(\hat{I}_{u,k}; \xi))$, where $f_{epn}$ denotes the MLP network, $\xi$ is the parameter of the MLP. $\mathbf{e_{u,k}}$ is the expertness metric for the $k$ rater on subject $u$. Furthermore, to generate expert-specific features, we then combine the latent variable $\mathbf{z}_{u,k}$ with the predicted expertness vector, and multiply them element-wise $\mathbf{\tilde{z}}_{u,k} = \mathbf{z}_{u,k}\otimes \mathbf{e_{u,k}}$. It is worth noting that the latent variable $\mathbf{z}_{u,k}$ is sampled from Equation. \ref{equ:posterior} and Equation. \ref{equ:prior} in the training and testing process, respectively. That is because the condition variable used in the posterior network is not accessible in the testing process, and we then generate latent variable from the prior network. To ensure the reliability of the output from the prior network, we train the two networks with the Kullback-Leibler divergence loss which penalizes the difference between the prior and posterior distributions:
\begin{equation}\label{equ:cvae_loss}
\begin{aligned}
\mathcal{L}_{\mathrm{EC-VAE}}= D_{K L}\left(Q_{\psi}(\mathbf{z}_{u,k}|\hat{I}_{u,k}, \mathbf{y_{u}}) \| P_\omega(\mathbf{z}_{u,k} \mid \hat{I}_{u,k})\right)
\end{aligned}
\end{equation}

%there are three main variables: conditioning variable $\hat{I}_{u,k}$ (the augmented image in our framework), latent variable $\mathbf{z}_{u,k}$, and output variable $\mathbf{y_{u}}$ (the label distributions in our framework). The latent variable $\mathbf{z}_{u,k}$
%is randomly sampled from a prior probability distribution modeled as a Gaussian distribution with mean $\boldsymbol{\mu}_{\text {prior }}(\hat{I}_{u,k};\omega)$ and variance $\boldsymbol{\sigma}_{\text {prior }}(\hat{I}_{u,k}; \omega)$:
%The output variable $Y_{u}$ is developed from $P_{\theta}(Y_{u} |\hat{I}_{u,k}, \mathbf{z}_{u,k})$, which is the likelihood of $P(Y_{u})$ given the latent variable $\mathbf{z}_{u,k}$ and the conditioning variable $\hat{I}_{u,k}$. 
%The posterior of $\mathbf{z}_{u,k}$ is defined as $Q_{\psi}(\mathbf{z}_{u,k}|\hat{I}_{u,k}, \mathbf{y_{u}})$. The loss of EC-VAE is formulated as:
%\begin{equation}\label{equ:cvae_loss}
%\begin{aligned}
%\mathcal{L}_{\mathrm{EC-VAE}}=& E_{\mathbf{z}_{u,k}\sim Q_{\psi}(\mathbf{z}_{u,k}|\hat{I}_{u,k}, \mathbf{y_{u}})}\left[-\log P_{\theta}(\mathbf{y_{u}}|\hat{I}_{u,k}, \mathbf{z}_{u,k})\right] \\
%&+D_{K L}\left(Q_{\psi}(\mathbf{z}_{u,k}|\hat{I}_{u,k}, \mathbf{y_{u}}) \| P_\omega(\mathbf{z}_{u,k} \mid \hat{I}_{u,k})\right)
%\end{aligned}
%\end{equation}
%Hence, the objection of the EC-VAE is to model the log-likelihood $P(\mathbf{y_{u}})$ under the mismatch of the prior and posterior distribution for the latent variable. 
To effectively reconstruct the feature maps for a single rater, we then combine the expert-invariant and expert-specific features by concatenating them in a new feature vector:
\begin{equation}\label{equ:reconstruct}
	f_{u,k}^{reconstruct} = concat([f_{u,k}^{EI}, \mathbf{\tilde{z}}_{u,k}]; \epsilon, \omega, \xi)
\end{equation}

\subsubsection{Attention-based Multi-rater Fusion Improves Inter-rater Ambiguity Exploitation}
The proposed attention-based multi-rater fusion (AMF) improves the traditional empirical-based multi-branch feature fusion strategy \citep{li2022ultra} with an adaptive one, which better exploits the ambiguity feature representations than existing methods. Specifically, based on the features generated from the multi-rater modeling $f_{u,k}^{reconstruct}$, we further explore the inter-rater ambiguities by mimicking the multi-rater fusion process with an attention-based multi-rater fusion module. The proposed multi-rater fusion module significantly improves the TC estimation performance by effectively leveraging the ambiguity for different raters. To be more specific, inspired by \citep{ji2021learning}, we first generate an 'expertness' vector $V_{u,k}$ as the prior knowledge about the expertise levels for rater $k$. However, unlike the implementation in \citep{ji2021learning}, which assigned a single expertness value for each rater with ad-hoc values, the proposed method learns an expertness vector for each rater. The learnable expertness vector enables the network to converge to the global optimum with accurate expertness for specific raters. Besides, a vector can more effectively model the expertness than a single scalar since the expertise level for a specific rater should be evaluated in many different aspects. In this work, the proposed method takes a simple yet effective way to generate the expertness vector for each rater by applying a Sigmoid function to the input features, $V_{u,k} = Sigmoid(f_{u,k})$. Furthermore, the features in different branches are effectively fused with weighted summation whose weights are the expertness vectors:
\begin{equation}
	f^{comb}_{u} = \sum_{k=1}^{K}f_{u,k}^{reconstruct}\times V_{u,k}
\end{equation}
where $f^{comb}_{u}$ denotes the combined features after conducting the expertness-aware multi-rater fusion.

\textbf{Summarized advantages:} Our IAE proposes a novel inter-rater ambiguity exploitation method. It generates diversified outputs in the feature space and effectively exploits the variability among them in a self-ensemble manner. Therefore, it ensures the reproduction of variability for multi-rater modeling, resolving the inter-rater ambiguity problem in existing LDL-based methods. 

\subsection{Template-based Label Distribution Generation Improves Intra-rater Ambiguity Modeling}\label{subsec:ldg}
The proposed TLDG presents a novel label distribution generation method tailored  for the TC estimation task, which better models the intra-rater ambiguity than existing methods. The proposed TLDG also enables the generation of label distributions even without prior assumptions on distribution types, thus improving the flexibility of label distribution learning. Specifically, it converts the single-value TC labels to discrete label distributions, which effectively models the ambiguity among all possible TC labels. The generated TC distribution comprises a group of probability values representing the description degree of each TC value for the input image. 
\begin{figure}
	\centering
	\includegraphics[height=6.305cm,width=8.8cm]{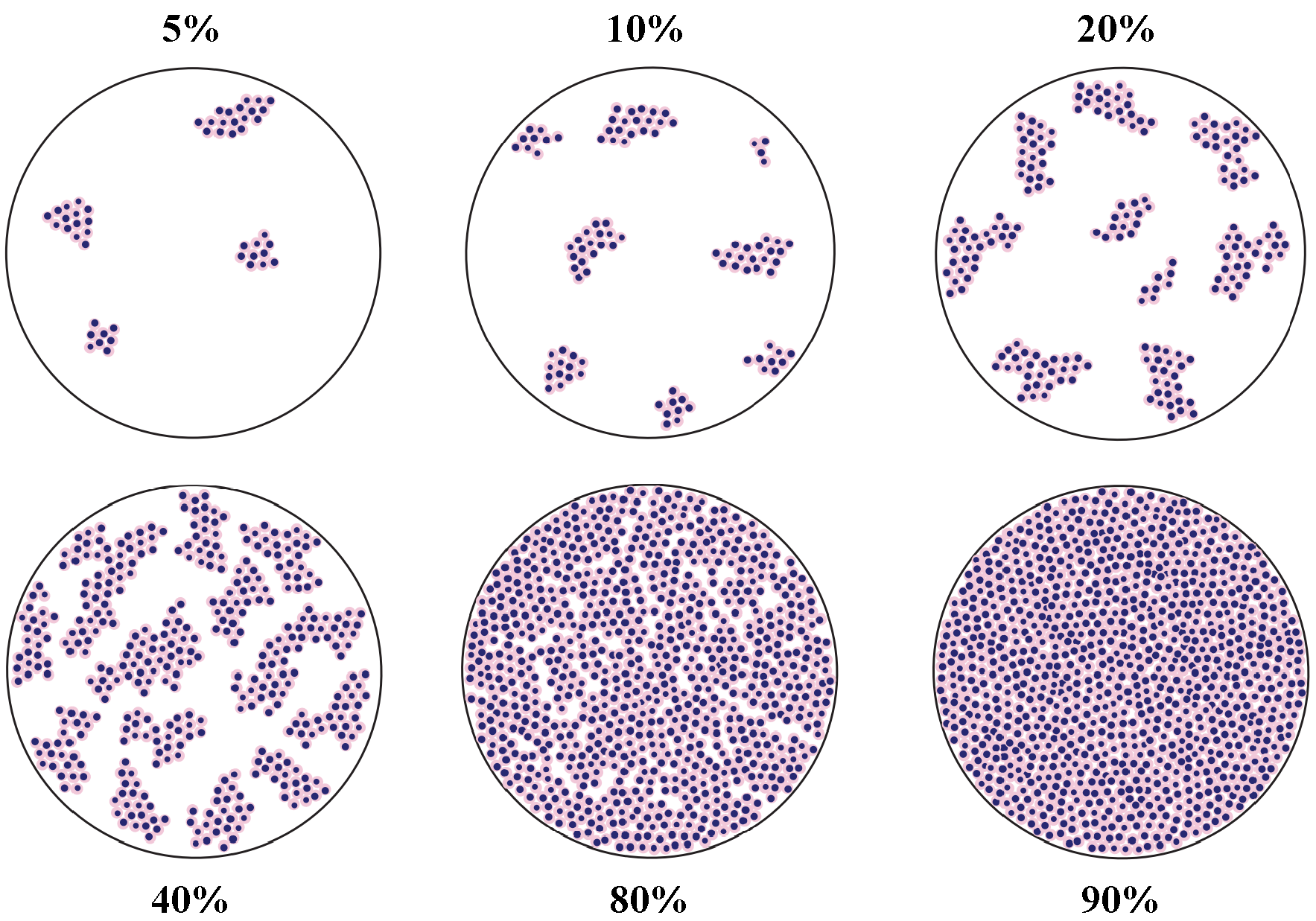}
	\caption[]{Our TLDG construct label distributions based on the templates utilized in the annotation of TC labels, which effectively incorporates the prior information of TC annotations and is tailored  for the given task. The tumor cellularity is annotated by comparing the given cellularity template and the target histopathological images. The cellularity template is adopted from MD Anderson Cancer Center at the University of Texas\footnote{\url{http://www3.mdanderson.org/app/medcalc/index.cfm?pagename=jsconvert3}}.} 
	\label{fig:tc_template}
\end{figure} 

According to \citep{symmans2007measurement}, the histologic estimate of the percentage of carcinoma in the tumor bed is realized by the following two steps: 
(1) The annotators scan across the sections of the tumor bed and then estimate the average cellularity from different microscopic fields.
(2) For the estimation of cancer cellularity in a single microscopic field, the annotator will compare the standard cellularity template (including cases with tumor cellularity:  0\%, 1\%, 5\%, 10\%, 20\%, 30\%, 40\%, 50\%, 60\%, 70\%, 80\%, 90\%, 100\%. Fig. \ref{fig:tc_template} illustrates some examples.) and choose the cellularity value that is closest to the given template. Based on the above observations, we then utilize these intermediate cellularity values as the anchor points and construct a label distribution upon them by measuring the distance between the anchor points and the TC values.
Specifically, we first arrange the TC score templates into an ordered label set $t\in \{t_{1}, t_{2},t_{i},...t_{n}\}$, where $n$ is the number of score templates, $t_{i}\in\left[0,1\right]$ are available TC score template. Given a TC value $s$ of a specific image $u$, we then construct a label distribution with label set $t$:
\begin{equation}
y_{u,i} =Softmax(-\frac{|t_{i}-s_{u}|}{\sigma}) = \frac{\exp \left(-c_i^{g t}\right)}{\sum_{i^{\prime}=1}^{n} \exp \left(-c_{i^{\prime}}^{g t}\right)}
\end{equation}
where $c_{i^{\prime}}^{g t}=\frac{|t_{i^{\prime}}-s_{u}|}{\sigma}$, $\sigma>0$ is the temperature parameter that controls the sharpness of the label distribution.

The advantages of the proposed label distribution generation method compared to the existing techniques are mainly twofold:
(1) Fewer hyper-parameters. Existing label distribution generation methods in \citep{yang2015deep, gao2017deep, chen2021attention, li2022ultra} have to set a hyper-parameter to determine the number of discretized scores, which are usually hard to tune. However, the proposed method effectively exploits the prior information and sets it as the number of cellularity templates used in the annotation process, which decreases the hyper-parameter and improves the model training.
(2) More flexible and effective. Most existing methods generate label distributions based on specific prior assumptions on label distribution types (e.g., Gaussian)\citep{gao2017deep, li2022ultra}, which would restrict the flexibility of model learning for leveraging TC ambiguity. 
The proposed method relaxes the distribution type constraint and constructs label distribution by measuring the distance between TC values and the cellularity templates, which improves the flexibility and efficiency of label distribution learning. 	

\textbf{Summarized advantages:} The TLDG proposes a novel label distribution generation method tailored for the TC estimation task. It avoids the tuning of hyper-parameters for discretized TC value and enables the generation of label distributions even without prior assumptions, thus effectively modeling the intra-rater ambiguity. 

\subsection{Restricted Distribution Loss for Accurate TC Estimation}\label{subsec:LDL}
For the first time, the proposed RDL improves the TC estimation by simultaneously regularizing the unimodal property of predicted distributions and promoting the consistency of the targets for LDL and TC estimation. Specifically, the proposed SLDL transfers the traditional TC regression problem to a label distribution learning problem, which better supervises the model to leverage the ambiguity of TC labels. Based on the features generated from the AMF module, the predicted TC distribution can be achieved by applying a softmax activation function:
\begin{equation}
p_{u,i}=\frac{\exp \left(f^{comb}_{u,i}\right)}{\sum_{i^{\prime}} \exp \left(f^{comb}_{u,i^{\prime}}\right)}, \quad i=1,2, \cdots, n
\end{equation}
where $f^{comb}_{u,i}$ denotes the $i$-th channel of enhanced feature from the AMF module. We then minimize the Kullback-Leibler (KL) divergence between the estimated TC distribution $\boldsymbol{p}_{u}$ and the Ground-truth label distribution $\mathbf{y_{u}}$:
\begin{equation}
\mathcal{L}_{KL}=K L\left\{\boldsymbol{p}_{u} \| \mathbf{y_{u}}\right\}=\frac{1}{U}\sum_{u}\sum_{i} p_{u,i} \log \frac{p_{u,i}}{y_{u,i}}
\end{equation}
where $U$ is the number of instances in a training batch.

However, directly learning the TC distribution by minimizing the KL-divergence loss would cause multimodal distribution and suffer from objective mismatch problems \citep{wang2021label, wang2021re}. 
For the multimodal distribution issue, it is worth noting that the TC labels change gradually. The differences between the test sample and the cellularity template increase when the label is far from the ground-truth TC labels. Therefore, the probabilities of adjacent labels concerning the TC samples should increase with the decrease of distances away from the ground-truth TC labels, i.e., the predicted TC distribution should be unimodal. For the objective mismatch problem, it is a rarely noticed issue in label distribution learning (LDL), which mainly points out the discrepancy between the targets of LDL and classification or regression. To address the above problems, the proposed SLDL improves the traditional KL-divergence loss by adding an extra regularization term and a mean value regression module to perform multi-task tumor cellularity learning. Firstly, we add an unimodal regularization to penalize the predicted distribution with multimodal distributions:
\begin{equation}
\begin{aligned}
\mathcal{L}_{ur}= &\sum_{i=1}^{i_u^{\star}} \operatorname{ReLU}\left(p_{u,i}-p_{u,(i+1)}\right) \\
&+\sum_{i=i_u^{\star}}^{n-1} \operatorname{ReLU}\left( p_{u,(i+1)}-p_{u,i}\right) 
\end{aligned}
\end{equation}
where $RELU(x)=max(0, x)$, $i_u^{\star} \in \{1,2,\dots n\}$ is the index of true value of sample $u$ in the ordered label set $t$. The proposed regularization effectively supervises label distribution learning and ensures the unimodal property of predicted distributions which is a significant factor in recovering the exact label distributions. 

Secondly, we also add a mean value regression (MVR) with mean square error loss function, and finally jointly perform TC distribution learning and TC score regression in a multi-task learning manner to resolve the objective mismatch problem:
\begin{equation}
\mathcal{L}= \underbrace{\mathcal{L}_{KL}+ \alpha\mathcal{L}_{ur}}_{\mathcal{L}_{dis}} + \beta\mathcal{L}_{mvr}
\end{equation}
where $\alpha, \beta$ represent the relative weights to balance the importance of unimodal regularization and TC score regression. $\mathcal{L}_{mvr}=\frac{1}{U}\sum_{u=1}^{U}\left\|s_{u}-\hat{s}_{u}\right\|^{2}_{2}$ is the mean square error, where $\hat{s}_{u}$ is the regression score after sigmoid function for subject $u$, $s_{u}$ is the corresponding TC label, $U$ is the total number of subjects in a batch. Finally, the total loss function for training the proposed SLDL is the combination of tumor cellularity distribution loss and the EC-VAE loss:
\begin{equation}
\mathcal{L}_{total}= \mathcal{L} + \mathcal{L}_{EC-VAE}
\end{equation}

\textbf{Summarized advantages:} The RDS proposes a novel loss function that regularizes the unimodal property of predicted distributions and promotes the consistency of the targets for label distribution learning and TC estimation, thus effectively overcoming the objective mismatch and distribution discrepancy problem in existing LDL-based TC estimation methods. 
\section {Experimental Setup}
\subsection{Materials}
To demonstrate the effectiveness of the proposed method, we utilize the public SPIE-AAPM-NCI BreastPathQ \footnote{\url{https://breastpathq.grand-challenge.org/}} dataset \citep{petrick2021spie} in our study. The dataset was collected from Sunnybrook Health Sciences Centre, Toronto, Canada, and it consisted of 69 WSI scans of hematoxylin and eosin (H\&E)-stained slides of resection specimens from post-NAT patients with invasive residual breast cancer. The slides were scanned at 20$\times$ magnification (0.5 $\mu$m/pixel) using an Aperio AT Turbo 1757 scanner. The dataset extracted 512$\times$512 image patches from the WSI scans, and each patch was annotated by the pathologists with tumor cellularity (TC) values ranging from $0\%$ to $100\%$. To ensure fair comparisons with other methods, we adopted the patches provided by the organizers of the challenge. In total, the dataset provides 2394 and 185 patches with TC labels for training and validation, and 1119 patches for testing whose TC labels are unavailable.

\subsection{Evaluation Metrics}
Following \citep{rakhlin2019breast}, we adopted Cohen's kappa (Kappa) \citep{mchugh2012interrater}, intra-class correlation (ICC) \citep{shrout1979intraclass} and mean square error (MSE) as the evaluation metrics. Noted that the Cohen's kappa is evaluated by binning the TC values into four classes of $0–25\%, 26–50\%,
51–75\%$, and $76–100\%$. The details of evaluation metrics are formulated as follows:
\begin{equation}
 Kappa = \frac{p_{o}-p_{e}}{1-p_{e}}
\end{equation}
where $p_{o} = \frac{1}{N} \sum_{l} n_{l}$ is the observed agreement between predicted TC class and the TC label class, $n_{l}$ is the number of items classified as $l$ by both predictions and class labels. $N$ denotes the total items to classify; $p_{e}=\frac{1}{N^{2}} \sum_{l} n_{l} \hat{n_{l}}$ denotes the probability of agreement by chance, $n_{l},\hat{n_{l}}$ are the number of items classified as $l$ by predictions and class labels, respectively.

\begin{equation}
ICC(2,1)=\frac{BMS-EMS}{BMS+(b-1)EMS+b(JMS-EMS)/n}
\end{equation}
where $BMS, EMS, JMS$ denote the intermediate results yield from the ANOVA (Analysis of Variance); $n,b$ are the number of targets and raters, respectively. For more details about the ICC metric, please refer to \citep{shrout1979intraclass}.

\begin{equation}
MSE =\frac{1}{N}\sum_{u=1}^{N}\left\|s_{u}-\widetilde{s}_{u}\right\|^{2}_{2}
\end{equation}
where $s_{u}$ and $\widetilde{s}_{u}$ are TC score labels and predicted TC scores, respectively. 
\subsection{Implementation Details}
Our model was trained on the NVIDIA RTX 3090 GPU for 300 epochs. For data pre-processing, we first normalized the input image patch by subtracting the mean and dividing it by the standard deviation. Besides, we randomly performed horizontal and vertical flips and elastic transforms in different branches of the network. Moreover, we chose the Adam as the optimizer. The initial learning rate was set to 1e-4, and the learning rate decayed by multiplying 0.1 every 100 epochs. We set the batch size as four in all our experiments. Furthermore, to speed up the training process and improve the learning, we first pre-trained the model with the best checkpoint achieved from the baseline model in ULTRA \citep{li2022ultra}. Then we started to train the whole network in an end-to-end manner. In the testing phase, the input image patches were also randomly augmented to mimic different raters; then the network predicted the TC distributions for input patches. After obtaining the predicted TC distribution by performing the softmax function, the TC estimation value was obtained by selecting the TC value with the largest probability among all possible TC scores. Finally, the predicted TC score was achieved by averaging the predictions from label distribution learning and the mean value regression.
\section{Experimental Results and Discussion}
In this section, we performed many experiments to demonstrate the superiority of the proposed SLDL. At first, we compared the SLDL with many state-of-the-art TC estimation methods, including segmentation-based (\textbf{SEG}), regression-based (\textbf{REG}), combined segmentation and regression (\textbf{REG/SEG}) and label distribution learning-based (\textbf{LDL}) methods. Then we performed several ablation studies to analyze the effectiveness of the innovations proposed in our method. In addtion, we analyzed the network architecture in terms of different hyper-parameter settings and innovations. Lastly, we discussed the components proposed in this paper and the configuration adjustments to other related tasks.
\begin{table*}
	\centering	
	\caption{Quantitative results (Mean with $95\%$ confidence intervals) demonstrate the advantages of our SLDL on the cellularity estimation task. Our SLDL achieved the best performance on different metrics. Bold text denotes the best result for that metric. $\star$ means the results achieved from the re-implementation by us. $\ast$ denotes significant improvement over the ULTRA (p-value$<$0.05) based on a paired t-test.}	
	\label{tab:SOTA_breastQ}
	\setlength{\tabcolsep}{1.5mm} % 此处将表格按照页面宽度调整		
	{\begin{adjustbox}{max width=\linewidth}\begin{tabular}[]{lcccc}	
			\hline		
			\toprule	
			\multirow{2}{*}{Methods} &\multirow{2}{*}{Type} &\multicolumn{3}{c}{Metrics}\\
			\cline{3-5}
			&&ICC$\uparrow$  &Kappa$\uparrow$  &MSE$\downarrow$ \\	
			\hline	
			\citep{peikari2017automatic}&SEG &0.750[0.710,0.790] 	&0.410[0.364,0.451] &0.032[0.024,0.035]\\
			\citep{akbar2019automated}&SEG &0.830[0.790,0.860] &0.520[0.457,0.561]	&0.027[0.022,0.031]	\\
			\hline
			GBT \citep{ke2017lightgbm}&REG &0.787[0.744,0,823] 	&0.571[0.520,0.622] &0.022[0.019,0.026]\\
			ResNet50\citep{he2016deep}&REG &0.867[0.844,0,894] 	&0.652[0.603,0,701] &0.011[0.009,0.012]\\
			Xception\citep{chollet2017xception}&REG &0.881[0.853,0,904] 	&0.669[0.616,0,713] &0.010[0.009,0.012]\\
			\citep{rakhlin2019breast}&REG &0.883[0.858,0,905] 	&0.689[0.642,0,734] &0.010[0.009,0.012]\\
			ResNet34\citep{he2016deep} &REG &0.901[0.870,0.930]	&0.688[0.602,0.774]	&0.015[0.011,0.019]\\	
			
			\citep{srinidhi2022self}$\star$ &REG &0.910[0.900,0.920]	&0.648[0.573,0.721]	&0.016[0.013,0.022]\\
			\citep{beckmann2022combination}$\star$ &REG &0.912[0.890,0.925]	&0.654[0.565,0.743]	&0.015[0.010,0.018]\\
			\citep{chambers2022cancer}$\star$ &REG/SEG &0.916[0.901,0.947]	&0.693[0.662,0.766]	&0.012[0.009,0.016]\\
			%&REG &0.868[0.840,0,892] 	&0.649[0.599,0,700] &0.011[0.010,0.012]\\
			\hline
			ULTRA \citep{li2022ultra}& LDL &0.941[0.920,0.950]	&0.703[0.620,0.787]	&0.011[0.007,0.014]\\
			SLDL &LDL&$\textbf{0.962[0.940,0.970]}^{\ast}$	&$\textbf{0.723[0.660,0.775]}^{\ast}$	&$\textbf{0.007[0.006,0.012]}^{\ast}$\\
			\bottomrule	
			\hline		
	\end{tabular}\end{adjustbox}}			
\end{table*}
%\begin{table}
%	\centering	
%	\caption{$p$-Values by performing paired t-tests between our proposed SLDL and other related works on ICC, Kappa and MSE demonstrate the differences among them are significant.}	
%	\label{tab:p_value}
%	\setlength{\tabcolsep}{1.5mm} % 此处将表格按照页面宽度调整		
%	{\begin{adjustbox}{max width=\linewidth}\begin{tabular}[]{lccc}	
%			\hline		
%			\toprule	
%		
%			Methods &ICC  &Kappa  &MSE \\	
%			\hline	
%			\citep{peikari2017automatic} &$\textless 0.001$& $\textless 0.001$	&-\\
%			\citep{akbar2019automated} &$\textless 0.001$& -	& -\\
%			GBT \citep{ke2017lightgbm} &$\textless 0.001$& $\textless 0.001$	&$\textless 0.005$\\
%			ResNet50\citep{he2016deep} &$\textless 0.001$& $\textless 0.005$	&$\textless 0.01$\\
%			Xception\citep{chollet2017xception} &$\textless 0.001$& $\textless 0.005$	&$\textless 0.01$\\
%			\citep{rakhlin2019breast} &$\textless 0.001$& $\textless 0.005$	&$\textless 0.01$\\
%			ResNet34\citep{he2016deep}  &$\textless 0.001$& $\textless 0.005$	&$\textless 0.01$\\
%			ULTRA \citep{li2022ultra} &$\textless 0.005$& $\textless 0.005$	&$\textless 0.01$\\
%			\bottomrule	
%			\hline		
%	\end{tabular}\end{adjustbox}}			
%\end{table}
\begin{figure*}
	\centering
	\includegraphics[height=11.07cm,width=16cm]{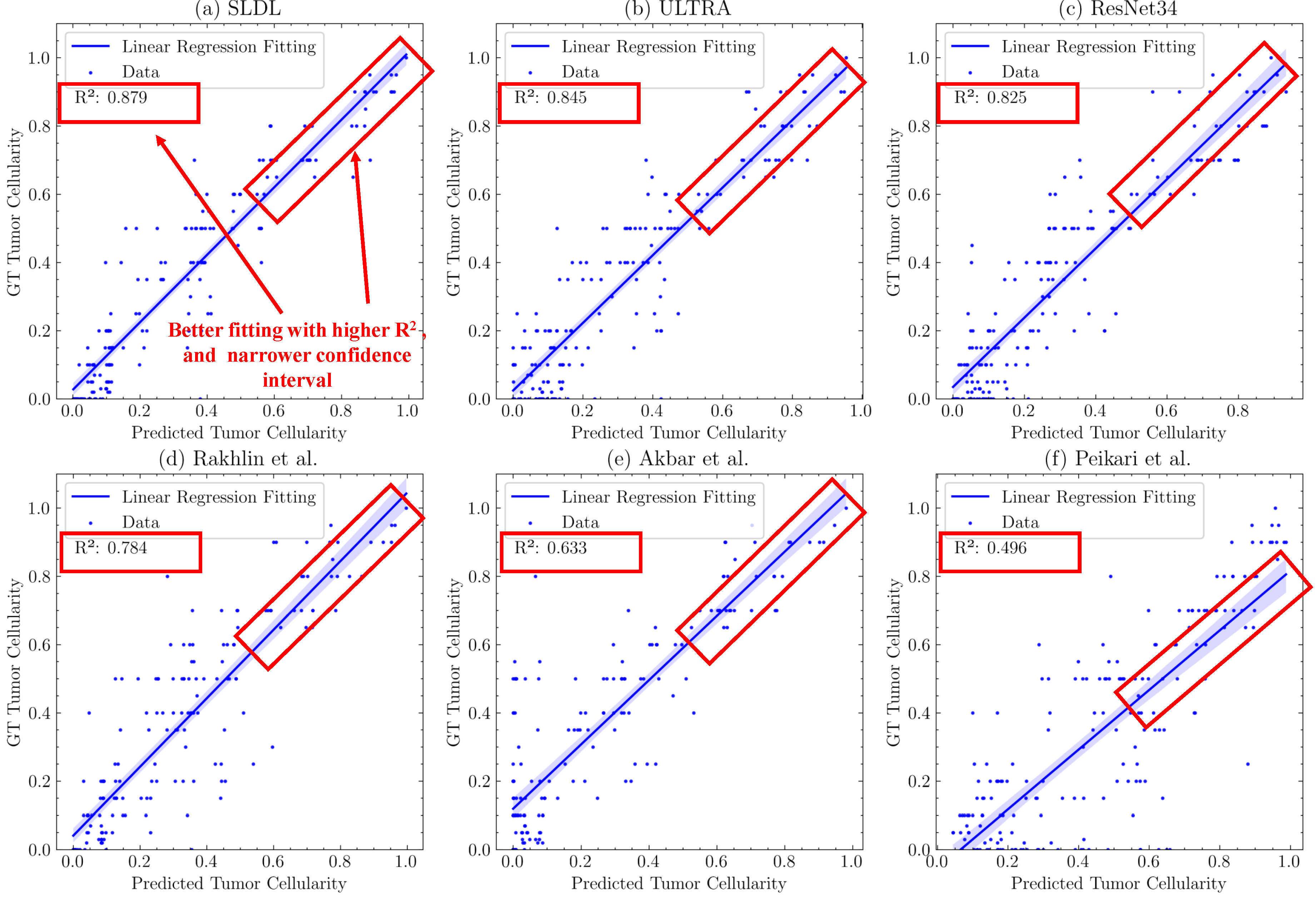}
	\caption[]{The superiority (higher $R^2$ and narrower $95\%$ confidence intervals) of the proposed SLDL compared to other SOTA methods on instance-level comparisons. $R^2$ is the coefficient of determination, demonstrating how well the regression line fits the observations. In each subplot, the blue line and blue dots denote the linear fitting lines and the true data points, respectively. The blue shadow area represents the $95\%$ confidence intervals.} 
	\label{fig:TC_regression}
	%	 From left to right, it denotes the original WSIs, the TC scores produced by the proposed ULTRA, ResNet34, Akbar et al. and Rakhlin et al., respectively. 
\end{figure*} 
\begin{table*}
	\centering	
	\caption{Ablation Studies on the tumor cellularity estimation task demonstrate significant improvements of the proposed innovations}	
	\label{tab:ablation}
	\setlength{\tabcolsep}{1.5mm} % 此处将表格按照页面宽度调整		
	{\begin{adjustbox}{max width=\linewidth}\begin{tabular}[]{ccccccccc}			
			\toprule
			\multicolumn{2}{c}{IAM} &\multicolumn{3}{c}{RDL}&\multirow{2}{*}{TLDG}   &\multicolumn{3}{c}{Metrics}\\
			\cline{0-4}
			\cline{7-9}
			AMF &EC-VAE &$\mathcal{L}_{ur}$ &$\mathcal{L}_{mvr}$ &$\mathcal{L}_{kl}$ & &ICC$\uparrow$  &Kappa$\uparrow$  &MSE$\downarrow$ \\
			\midrule
			& &&&&&0.901[0.870,0.930]	&0.688[0.602,0.774]	&0.015[0.011,0.019]\\
			& &&&$\checkmark$&&0.913[0.910,0.922]	&0.689[0.672,0.704]	&0.017[0.016,0.019]\\
			& &&$\checkmark$&$\checkmark$&&0.939[0.928,0.945]	&0.693[0.672,0.737]	&0.013[0.012,0.015]\\
			& &$\checkmark$&$\checkmark$&$\checkmark$&&0.948[0.942,0.950]	&0.713[0.670,0.732]	&0.011[0.007,0.014]\\
			&$\checkmark$&$\checkmark$&$\checkmark$&$\checkmark$&&0.953[0.938,0.966]	&0.716[0.652,0.745]	&0.010[0.008,0.013]\\
			$\checkmark$ &$\checkmark$ &$\checkmark$&$\checkmark$&$\checkmark$&&0.956[0.945,0.960]	&0.718[0.648,0.756]	&0.008[0.006,0.011]\\
			$\checkmark$ &$\checkmark$ &$\checkmark$&$\checkmark$&$\checkmark$&$\checkmark$&\textbf{0.962[0.940,0.970]}	&\textbf{0.723[0.660,0.775]}	&\textbf{0.007[0.006,0.012]}\\	
			\bottomrule		
	\end{tabular}\end{adjustbox}}			
\end{table*}
\subsection{Quantitative Results Shows Metric Superiority}
The LDL-based methods demonstrate great superiority in tumor cellularity estimation tasks compared to other different SOTA methods (Table \ref{tab:SOTA_breastQ}). Besides, we found three interesting observations from Table \ref{tab:SOTA_breastQ}. (1) The regression-based methods generally achieve better results than the segmentation-based methods. For example, the results for \citep{rakhlin2019breast} improve the ICC by $6.39\%$ compared to that of \citep{akbar2019automated}. This is because the weakly supervised cell segmentation strategy with coarse segmentation labels cannot realize accurate cell segmentation. Besides, the tumor mask alone cannot provide sufficient features for the tumor cellularity estimation task either. (2) The combination of segmentation and regression improves the performance compared to both segmentation-based and regression-based methods. It improves the best segmentation-based method for $10.36\%$ and $33.27\%$ on ICC and Kappa, respectively, and decreases the MSE by $55.56\%$. Meanwhile, it also improves the best regression-based method for $0.44\%$ and $5.96\%$ on ICC and Kappa, respectively, and decrease the MSE by $20.00\%$. The performance improvements prove that the combination of regression and segmentation methods could help improve the performance of TC estimation. (3) The LDL-based methods generally improve the performance over segmentation-based, regression-based and the combination methods. Specifically, the SLDL improves the ICC by  $15.9\%$, $5.48\%$ and  $5.02\%$ compared to the best results in each category, respectively. The improvements mainly attribute to label distribution learning which effectively explores the TC label ambiguity. 

Moreover, for the LDL-based methods, the proposed SLDL improves the original ULTRA \citep{li2022ultra} in all three metrics, resulting in $2.23\%$ ICC increase, $2.84\%$ Kappa increase, and $27.2\%$ MSE decrease. This is mainly because the SLDL adopted better multi-rater modeling and fusion strategy and optimized the model with more comprehensive loss functions than the original ULTRA. In addition, we added significance testing to further prove the improvements of the journal paper (SLDL) over the conference paper (ULTRA). It demonstrates that the improvements are statistically significant (p-value$<$0.05 for ICC, Kappa, and MSE metrics). We assumed that the TC estimation metrics of the SLDL and ULTRA are random variables $Y_{1}$ and $Y_{2}$, respectively, each following a Gaussian distribution, i.e., $Y_{1}\sim N(\mu_{1}, \sigma_{1})$, $Y_{2}\sim N(\mu_{2}, \sigma_{2})$. The difference between $Y_{1}$ and $Y_{2}$ is defined as $D = Y_{1}-Y_{2}$. We utilized the paired t-test to determine whether the performance gains obtained by the proposed SLDL (The journal version) over the ULTRA (The conference version) are statistically significant. The paired t-test results demonstrate that the calculated p-value for ICC, Kappa, and MSE are 7.12e-3, 9.36e-3, and 1.48e-2, respectively. All p-values for different metrics are smaller than the given significance level $\alpha= 0.05$; hence the performance gains obtained by the proposed SLDL over the ULTRA are statistically significant.

We further reproduced several different SOTA methods (including SEG-based, REG-based, and LDL-based) and compared predicted and ground-truth tumor cellularity in instance-level (Fig. \ref{fig:TC_regression}). The results demonstrate strong correlations between the predicted and GT TC values ($R^2=0.879$) by the proposed SLDL and outperforms all existing SOTA methods.
%\subsection{Qualitative Results Shows Visual Superiority}
%Following \cite{akbar2019automated}, we visualize the TC estimation on the whole slide images (WSI) as heatmaps overlaid on original digital slides by performing patch-wise TC estimation in a sliding window fashion. Fig. \ref{fig:wsi} illustrates the heatmap results. 
%\begin{figure*}
%	\centering
%	\includegraphics[height=6.709cm,width=16cm]{images/wsi_result.png}
%	\caption[]{TC scores generated on WSIs of the BreastPathQ validation set.The color blue denotes healthy tissue with TC equal to $0\%$ and red denotes malignant with TC equal to $100\%$.} 
%	\label{fig:wsi}
%\end{figure*} 
\subsection{Ablation Studies Demonstrate Improvement of the Innovations}
The ablation studies on tumor cellularity estimation tasks demonstrate significant improvement of the proposed innovations. The baseline network (the first row in Table \ref{tab:ablation}), which only utilized the ResNet34 to regress the TC value, achieved $0.901, 0.688$, and $0.015$ on ICC, Kappa, and MSE , respectively. By adding the proposed RDL and only utilizing KL-divergence loss in the objective function, the ICC and Kappa metrics increased by $1.33\%$ and $0.15\%$, and the MSE also increased by $13.33\%$. The ICC and Kappa improvements attribute to the ambiguous information exploited by the label distribution learning. It achieved worse performance on MSE because of the objective mismatch problem. The proposed $\mathcal{L}_{mvr}$ effectively resolves the objective mismatch problem in the distribution learning and further improves the ICC and Kappa by $2.85\%$ and $0.58\%$, and decreases the MSE by $23.53\%$, respectively. The proposed $\mathcal{L}_{ur}$ further enhances the label distribution learning and makes $0.948, 0.713$, and $0.011$ on ICC, Kappa, and MSE, which shows its great advantage. The proposed IAM effectively leverages the inter-rater variability for better ambiguity exploitation. Specifically, the proposed EC-VAE produces more diversified feature representations for better multi-rater modeling, thus achieving $0.53\%$ and $0.42\%$ improvements for ICC and Kappa. Furthermore, by adding the AMF module, the network more efficiently utilizes the features generated from the EC-VAE and achieves $0.956, 0.718$,and $0.008$ on ICC, Kappa, and MSE. Moreover, the proposed TLDG effectively constructs the label distributions based on the annotation process, better modeling the intra-rater ambiguity in TC labels, further improving the ICC and Kappa by $0.63\%$ and $0.7\%$, and decreasing the MSE by $12.5\%$. Therefore, the proposed SLDL finally achieves $0.962, 0.723$, and $0.007$ on ICC, Kappa, and MSE by adding the proposed innovations, demonstrating superior TC estimation performance.
\begin{figure*}
	\centering
	\includegraphics[height=4.954cm,width=18cm]{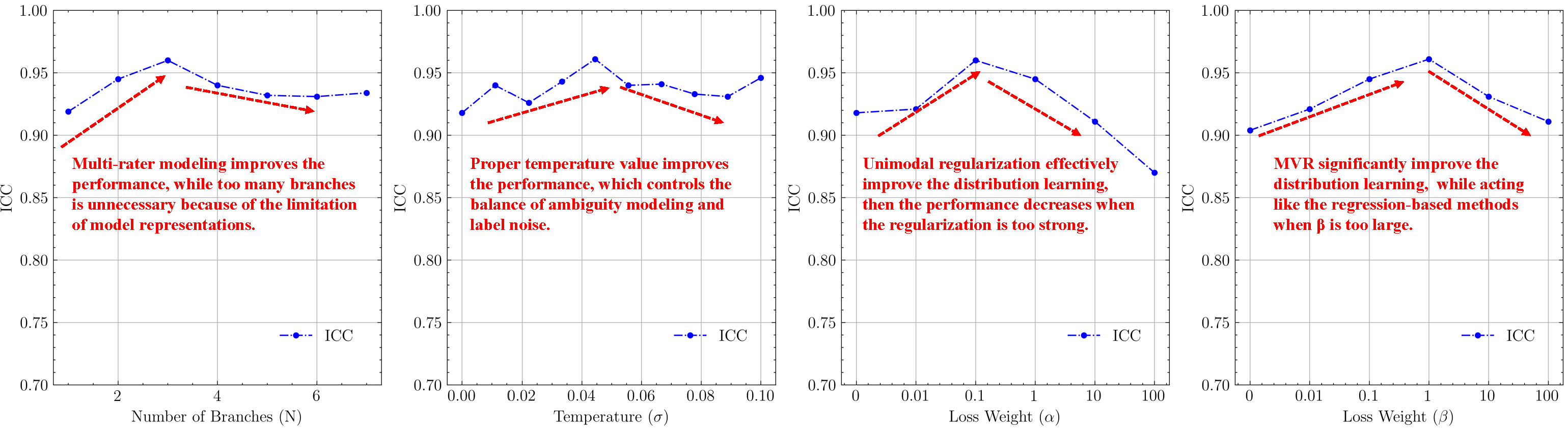}
	\caption[]{Hyperparameter analysis on the tumor cellularity estimation task. We analyzed four important hyperparameters in the proposed framework, including the number of branches (K), the temperature ($\sigma$) in label distribution generation, loss weight for unimodal regularization($\alpha$), and loss weight for MVR ($\beta$).} 
	\label{fig:hyperparameters}
\end{figure*} 
\begin{figure}
	\centering
	\includegraphics[height=5.8cm,width=8.8cm]{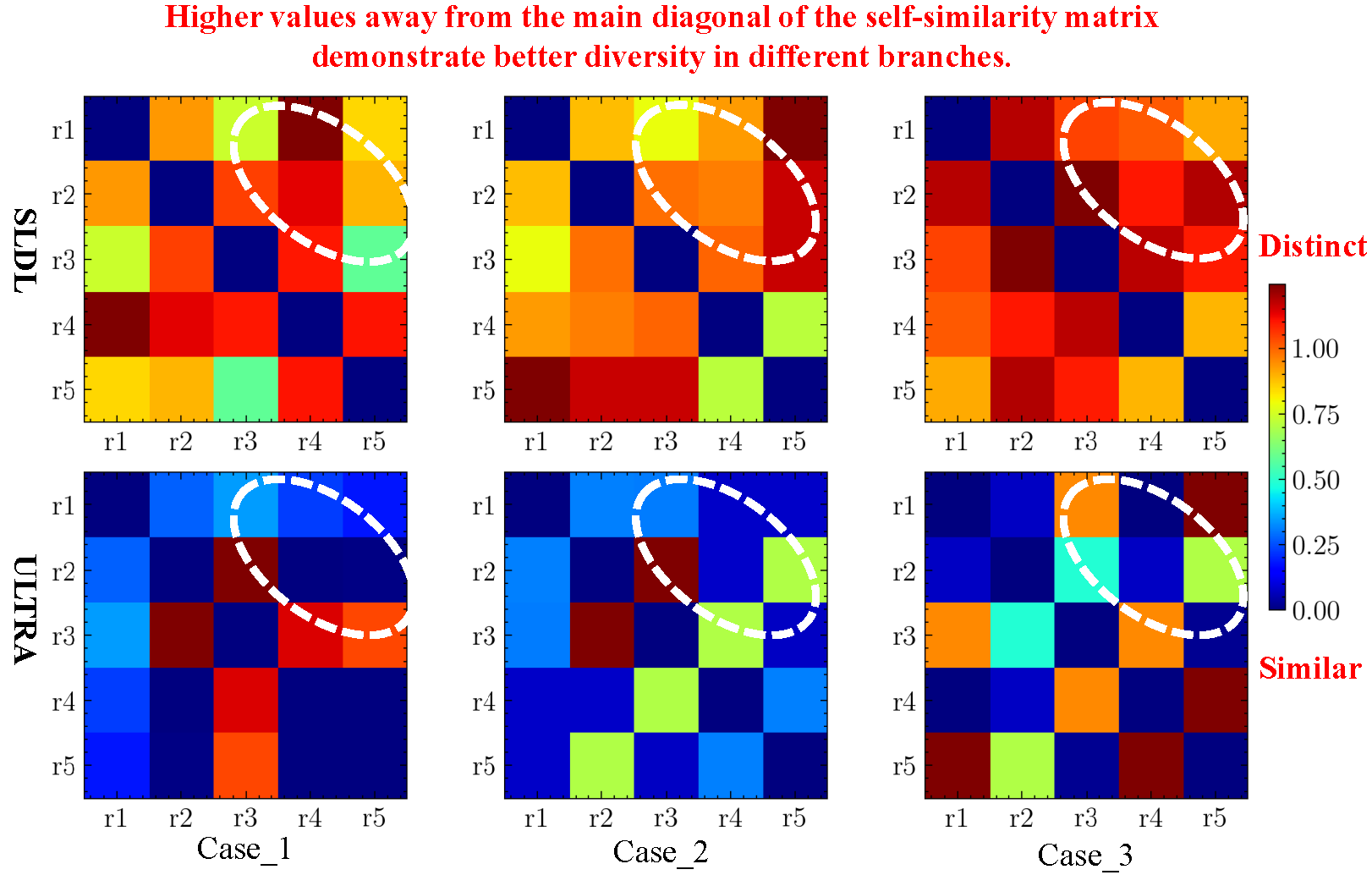}
	\caption[]{The self-similarity matrices demonstrate better diversity in multi-rater modeling for the proposed SLDL (Higher values away from the main diagonal compared to ULTRA.). The first and the second rows denote three cases of the self-similarity matrix for the SLDL and ULTRA, respectively. A large value means more distinct, while a small value means more similar. In this figure, we set $K=5$, 'r1,r2,r3,r4,r5' denote different branches in the multi-rater modeling.} 
	\label{fig:feature_diversity}
\end{figure}
\subsection{Analysis of the Network Architecture}
\subsubsection{Different Hyper-parameter Settings}
The analyses of different hyper-parameters demonstrate the essence of the proposed innovations (Fig. \ref{fig:hyperparameters}). First, we tested the different numbers of branches. Due to hardware restrictions, we only tested $K={1,2,\dots, 7}$. The experimental results demonstrate that the inter-rater variability modeling significantly improves the TC estimation performance. However, the performances slightly decrease when $K>3$. This is because larger variations caused by more branches can somehow introduce noises, exacerbating the model learning. Then we tested different temperature $\sigma$ settings in the TLDG. Specifically, we uniformly sampled ten values for $\sigma$ in range $\left[0,0.1\right]$. Experimental results show that $\sigma$ should be set neither too large nor too small. This is reasonable since $\sigma$ controls the uncertainty of the TC label. Large $\sigma$ would introduce extra label noise, while small $\sigma$ would not be enough to represent the ambiguity. In addition, we tested the weights of different losses: $\alpha$ and $\beta$. $\alpha$ is the weight of unimodal regularization, which greatly improves the distribution learning when $\alpha < 0.1$, but it decreases the performance when the weight is larger than 0.1. This is because too large regularizations on the unimodal property would make the network hard to learn the accurate label distribution, thus decreasing the overall performance. $\beta$ is the weight of mean value regression; the experimental results show that it significantly improves the performance when $\beta<1$ and the performance degrades when $\beta$ is too large. This is because proper supervisions of the mean value for the distribution loss would be of great help to address the objective mismatch problem, while it gradually turns into the regression-based methods when $\beta$ is too large.
\begin{table*}
	\centering	
	\caption{Quantitative results (Mean with $95\%$ confidence intervals) demonstrate the advantages of expertness vector. Bold text denotes the best result for that metric. 'SRV' means a stable random vector, 'SRS' means a stable random scalar, 'LS' means a learnable scalar and 'OHV' means one-hot vector (only select a random expert). 'LV' means a learnable vector.}	
	\label{tab:expertness-vector}
	\setlength{\tabcolsep}{1.5mm} % 此处将表格按照页面宽度调整		
	{\begin{adjustbox}{max width=\linewidth}\begin{tabular}[]{lccc}	
			%\hline		
			\toprule
			\multirow{2}{*}{Methods} &\multicolumn{3}{c}{Metrics}\\
			\cline{2-4}
			&ICC$\uparrow$  &Kappa$\uparrow$  &MSE$\downarrow$ \\	
			\hline
			SRV  &0.943[0.927,0.959]	&0.692[0.651,0.723]	&0.010[0.008,0.015]\\
			SRS   &0.938[0.918,0.954]	&0.688[0.642,0.731]	&0.011[0.009,0.016]\\
			OHV   &0.924[0.903,0.935]	&0.681[0.628,0.714]	&0.016[0.012,0.019]\\
			LS   &0.954[0.926,0.959]	&0.702[0.646,0.751]	&0.009[0.007,0.015]\\
			Ours(LV) &\textbf{0.962[0.940,0.970]}	&\textbf{0.723[0.660,0.775]}	&\textbf{0.007[0.006,0.012]}\\
			\bottomrule	
			%\hline		
	\end{tabular}\end{adjustbox}}			
\end{table*}
\subsubsection{Better Diversity for Inter-rater Modeling}
Our EC-VAE extracts more diverse feature representations for better inter-rater modeling by sampling from a Gaussian latent space. We compared the diversity of feature maps generated in the multi-rater modeling via the self-similarity matrix \citep{junejo2008cross, muller2007transposition}. Each item in the self-similarity matrix measures the similarity of two vectors (In our case, two vectors are feature vectors from different branches, and we take the cosine distance as the similarity metric.). A large value means the feature vectors from two branches are more distinct, while a small value denotes that these feature vectors are more similar. Fig. \ref{fig:feature_diversity} illustrates the feature diversity map for SLDL (The first row) and ULTRA (The second row).  The low cosine distance values in the self-similarity matrix of the second row demonstrate that the feature representations in ULTRA lack diversity among different branches and hence cannot effectively reproduce the variability for different experts. This is mainly because of the feature homogeneity induced by the same network with augmented inputs. However, the results in the first row demonstrate that the proposed SLDL achieves better diversity for the inter-rater modeling. This is because the proposed EC-VAE randomly samples specific features from different low-dimensional latent spaces for each branch, thus generating diverse features for different experts. These diverse features enable the network to effectively reproduce the variations in the annotation process and further improve the model learning by fully exploiting the inter-rater variability.  
\begin{figure}
	\centering
	\includegraphics[height=5.576cm,width=8.8cm]{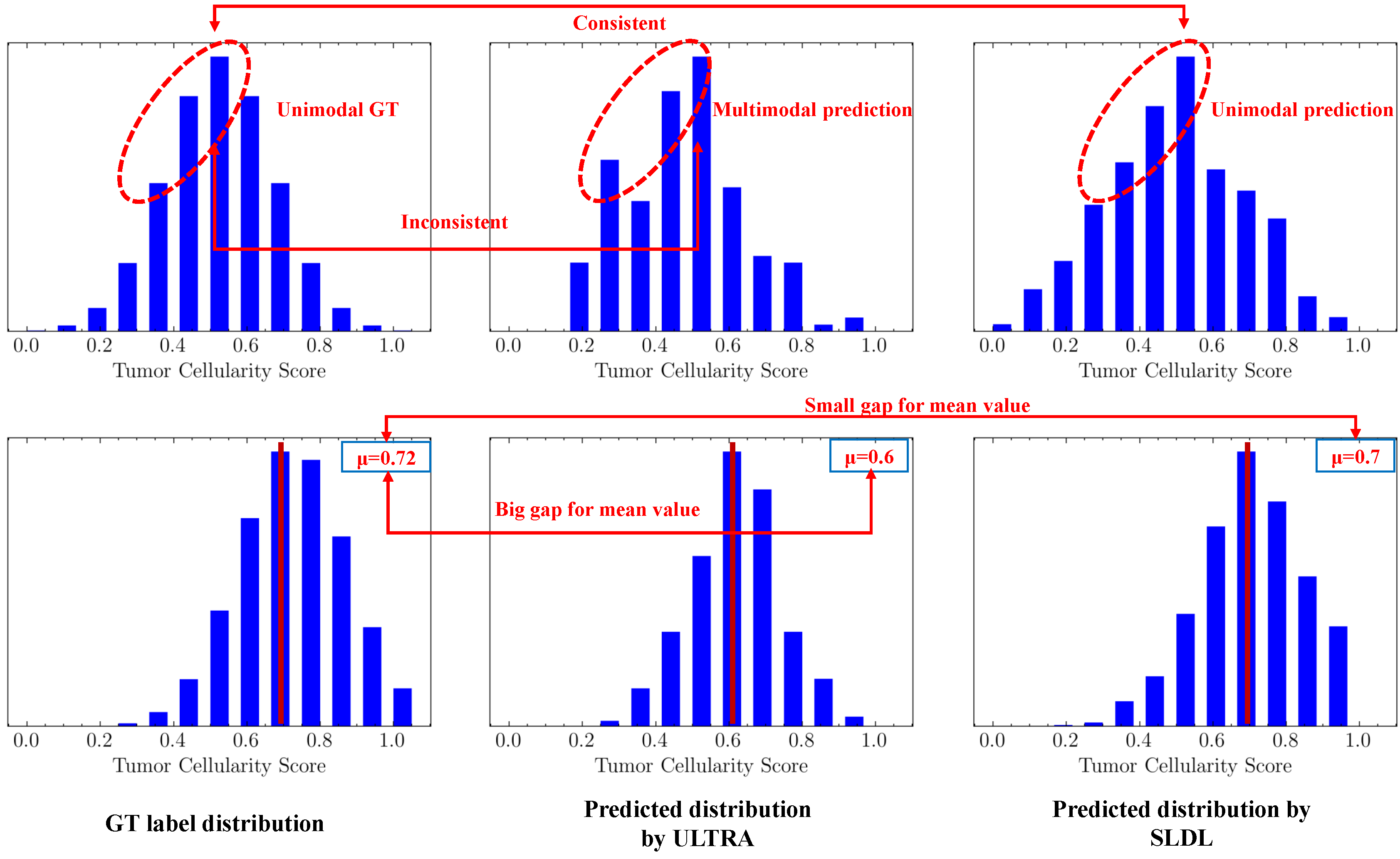}
	\caption[]{Two cases demonstrate better distribution learning than the ULTRA (Unimodal property retention and smaller gap for mean value ). We visualized two cases of instances for the tumor cellularity distribution estimation. The first, second, and third columns represent the ground-truth label distribution, the distribution predicted by ULTRA and SLDL, respectively. Compared to the distribution predicted by ULTRA, the predictions from SLDL ensure the unimodal property and achieve more accurate mean values.} 
	\label{fig:distribution_pred}
\end{figure} 
\subsubsection{Better TC Estimation with Restricted Distribution Loss}
Our RDL improves TC estimation by effectively regularizing the unimodal property of the predicted distributions and resolving the objective mismatch problem. We visualize the predicted TC distributions by the ULTRA and the SLDL in Fig. \ref{fig:distribution_pred}. The first, second, and third columns represent the ground-truth label distribution, the distribution predicted by ULTRA and SLDL, respectively. The results in the second column demonstrate that some of them would achieve multimodal distributions. This is because solely optimizing the model learning with KL-divergence loss cannot provide enough restrictions for the unimodal property of the distribution. However, the proposed SLDL (The third column) effectively supervises the model learning by adding unimodal regularization and ensures the unimodal of the predicted distributions. Moreover, compared to the predicted distributions from ULTRA, the mean values of the predicted distributions from the proposed SLDL are much closer. This improvement mainly attributes to the mean value regression module, which simultaneously supervises the distribution learning and the mean value regression in a multi-task learning manner. By performing multi-task learning, each task benefits from the other and further improves the overall performance. 
\begin{table*}
	\centering	
	\caption{Quantitative results (Mean with $95\%$ confidence intervals) demonstrate the advantages of improvements by adding augmentations. Bold text denotes the best result for that metric. $Aug\_train$ and $Aug\_test$ means the augmentations performed in the training and testing phase, respectively.}	
	\label{tab:ablation_augmentation}
	\setlength{\tabcolsep}{1.5mm} % 此处将表格按照页面宽度调整		
	{\begin{adjustbox}{max width=\linewidth}\begin{tabular}[]{lccc}	
			%\hline		
			\toprule	
			\multirow{2}{*}{Methods} &\multicolumn{3}{c}{Metrics}\\
			\cline{2-4}
			&ICC$\uparrow$  &Kappa$\uparrow$  &MSE$\downarrow$ \\	
			\hline
			SLDL w/o $Aug\_train$  &0.947[0.923,0.956]	&0.687[0.621,0.735]	&0.012[0.010,0.017]\\
			SLDL w/o $Aug\_test$  &0.950[0.932,0.962]	&0.694[0.632,0.748]	&0.010[0.009,0.014]\\
			SLDL &\textbf{0.962[0.940,0.970]}	&\textbf{0.723[0.660,0.775]}	&\textbf{0.007[0.006,0.012]}\\
			\bottomrule	
			%\hline		
	\end{tabular}\end{adjustbox}}			
\end{table*}
%\section{Discussion}
\subsubsection{Better Ambiguity Modeling with Learnable Expertness Vector}
To demonstrate the effectiveness of the proposed learnable expertness vector and its superiority over other different settings, we added four experiments to test different settings of the 'expertness vector.' For example, a stable random vector (SRV), a stable random scalar (SRS), or a learnable scalar (LS) and one-hot vector (only select a random expert, OHV). Table \ref{tab:expertness-vector} illustrates the experimental results; it demonstrates that the learnable 'expertness' ('LS' and 'LV') outperforms the ad-hoc 'expertness' (e.g., 'SRV,' 'SRS,' and 'OHV'). Meanwhile, the vector form of 'expertness' is better than the single-value 'expertness' since 'LV' and 'SRV' are superior to the 'LS' and 'SRS', respectively. 'OHV' achieves the worse results since it only considers a single branch’s score, which is inferior to the multi-rater counterparts. 

\subsection{Discussion of the augmentation in our framework}
In the proposed SLDL, we performed data augmentation not only in the training phase but also in the testing phase. Both augmentation phases are significant in our framework. 

(1) The augmentation in the training phase enables better modeling variations of the annotation process for different raters. To improve the variation modeling, we mimicked the annotation of different raters with two aspects: visual discrepancy and decision discrepancy for different raters.  For the visual discrepancy modeling, we intended to utilize different kinds of random augmentations (including horizontal and vertical flips, elastic transforms, color transforms, etc.) to mimic the discrepancy of different raters.
For the decision discrepancy modeling, we proposed the expertness-aware conditional VAE model by combining the features sampled from the latent space and the expertness generated from the expertness prediction network. The combinations of visual discrepancy and decision discrepancy modeling significantly improve the variations of the annotation for different raters.
 
(2) For the augmentation in the testing phase, our framework utilized a similar strategy as test-time-augmentation (TTA) \citep{shanmugam2021better,wang2019aleatoric} to improve the performance. The only difference is that the TTA performs fusions of predictions from different augmentations, while the proposed SLDL performs fusions of features from different augmentations in the intermediate step in the framework.

To further demonstrate the effectiveness of the augmentation in our framework, We added two more ablation studies, $SLDL\quad w/o\quad Aug\_train$ and $SLDL\quad w/o \quad Aug\_test$, which perform the SLDL without augmentation in the training and testing phase, respectively. Table \ref{tab:ablation_augmentation} illustrates the experimental results; they demonstrate that it would deteriorate the performance when skipping either augmentation operation in the SLDL, proving that the augmentations in our framework are significant.

\subsection{Discussion of the configuration and setting adjustments to other tasks}
Although the proposed SLDL is designed for solving the tumor cellularity estimation task, it is rather general and can be easily adapted to other tasks with only minor modifications. For parameter adjustments, they depend on different tasks; ones should tune by themselves in their specific tasks, such as general deep learning hyper-parameters, number of branches ($K$), dimension of the latent space ($M$), etc. For settings adjustments, the only setting that needs to be changed when transferring the SLDL to other tasks is the label distribution generation module in the framework. The modules designed in the proposed SLDL are mostly task-agnostic except for the “Template-based Label Distribution Generation,” which is tailored for the TC estimation task. Therefore, to apply the proposed SLDL model to other related datasets, the readers should change the label distribution generation method, a possible alternative is the Gaussian-distribution-based label distribution generation method, which makes the hypothesis that the label distribution is Gaussian distribution, the detailed label distribution generation process proposed is illustrated in the conference version \citep{li2022ultra}. 
\begin{figure*}
	\centering
	\includegraphics[height=8.378cm,width=16cm]{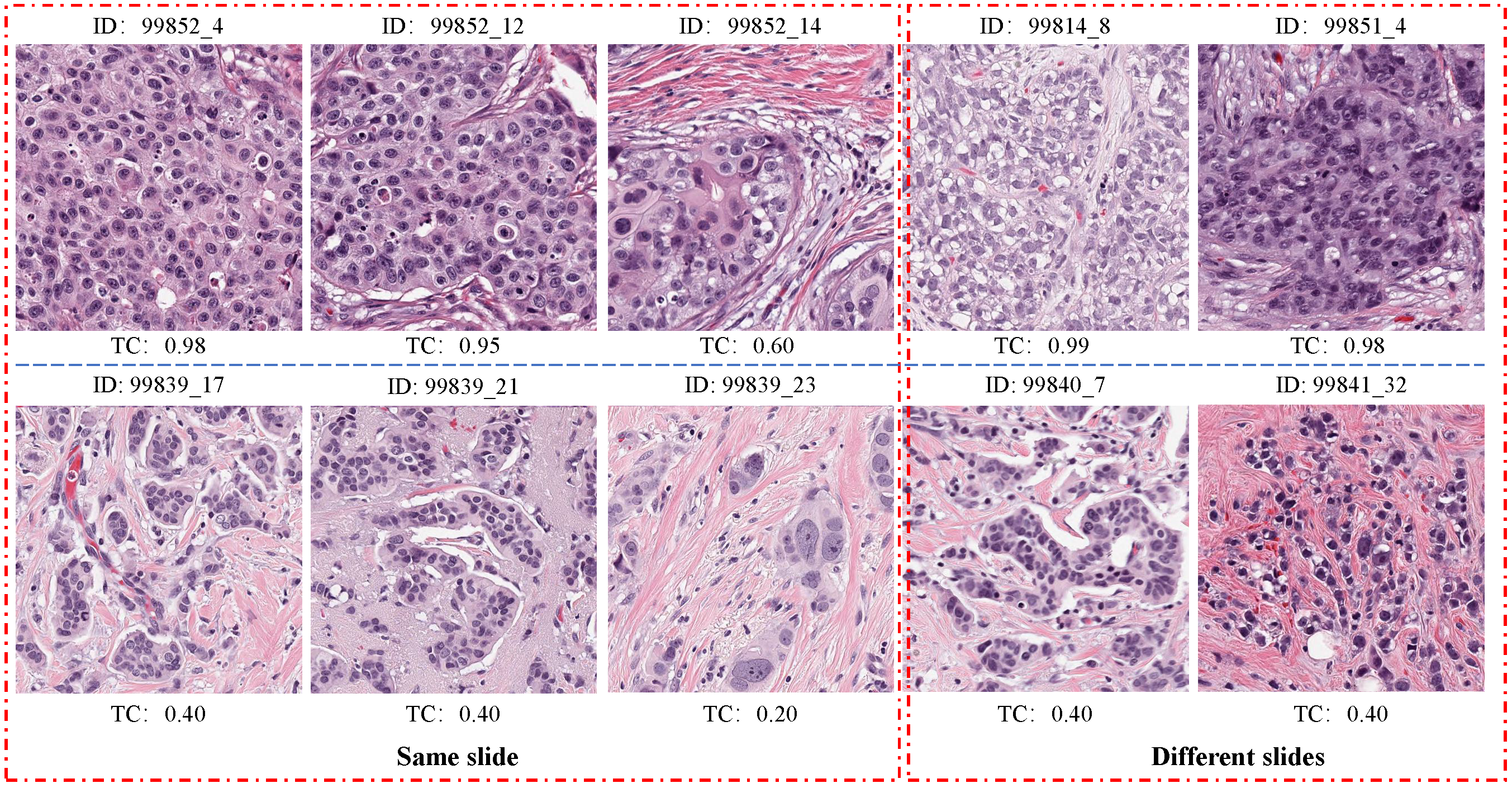}
	\caption[]{The variabilities between patches in different slides vs. between patches in the same slide. The structure of the ID is $\{Slide\}\_\{patch\_num\}$ The first three columns are from the same slide, while the rest columns are from different slides with similar TC values compared to the first column.} 
	\label{fig:variability}
\end{figure*} 
\subsection{Discussion of the Expertness vector}
The expertness vectors proposed in Sec.\ref{subsec:MBFF} effectively model the experience of different annotators in the proposed SLDL, thus promoting diversified single-rater modeling. The idea of expertness vector modeling is motivated by \citep{ji2021learning}, the 'expertness vector' first models the importance of different raters based on the input features by effectively generating optimal weight vector combinations in different branches and then take the importance of different raters as the reasonable estimation of the experiences of the annotators. 

(1) Varied weight vectors model the importance of different raters. We assume the label fusion process is based on the importance-weighted multi-rater aggregation. Hence, we can estimate the importance of different raters based on the optimal weight combinations in different branches. However, the weight vector calculation is an inverse problem; the direct problem is: each annotator makes predictions for a specific image, then based on the importance of the annotator (the 'expertness vector'), the final prediction is achieved from the weighted combination of the predictions from different annotators with 'expertness vector' as the weights. However, like all inverse problems, the 'expertness vector' would have infinite solutions. To obtain a reasonable solution, similar to the traditional methods for solving the inverse problem, we introduced an assumption to solve the 'expertness vector' problem: The label generated from multiple annotators is based on importance-weighted fusion. Thus, when we obtain the optimal predicted result in our framework, the corresponding weight vectors are reasonable estimations of the importance of different annotators. 
 
(2) The importance vectors ('expertness vectors') from the input features are reasonable estimations of the experiences of different annotators. We also assume that the experience of an annotator can be modeled as an importance vector. In fact, it is reasonable to measure the importance of different raters based on their expertise level. Thus, in our framework, we designed a neural network to predict importance vectors (each value represents a specific score concerning the expertise level, e.g., education level, years of work, age, etc. We rescale these scores to [0,1]; hence the closer values in the importance vector reach 1, the higher the experience level of the annotator is.) and take them as reasonable estimations of the experiences of different annotators. 
\subsection{Discussion of the variability between slides vs between patches in the same slide}
Our work effectively leverages the significant correlations among input patches with adjacent labels to resolve the label ambiguity issue. As described in the dataset section, the patches used in our work come from the whole slide images, thus inducing variabilities for patches in the same slide or different slides (Fig. \ref{fig:variability}). Although there exist variabilities between slides vs between patches in the same slide (e.g., patches with close TC values ($ID:99852\_4$ and $ID:99852\_12$, same slide) are similar with significant correlations, while $ID:99852\_4 $ and $ID:99814\_8$ (different slides) are less similar.), they are distinct for different TC values or different positions in the slide (e.g., the variability between $ID:99839\_17$, $ID:99839\_21$ and $ID:99840\_7$ are different from that of $ID:99839\_17$, $ID:99839\_21$ and $99841\_32$); thus they are unreliable for modeling. 

However, the correlations among inputs with adjacent labels are more reliable for modeling because the correlations for patches with closer TC values are greater than that of farther TC values for most cases (for example, the number of tumor cells), which are stable for different positions or TC values. Therefore, compared to the variabilities between slides vs between patches in the same slide, which are distinct under different scenarios, the correlations among adjacent labels are more reliable for modeling. 

\section {Conclusion}
Our proposed SLDL framework provides a powerful label distribution learning benchmark for tumor cellularity estimation tasks. It effectively improves label ambiguity exploitation and tackles the challenges in LDL-based tumor cellularity estimation tasks. The proposed IAM effectively models the inter-rater variability and the expertness of different raters, thus allowing effective inter-rater ambiguity exploitation. Our TLDG introduces a novel label distribution generation method tailored for the TC estimation task, which avoids the tuning of hyper-parameters for discretized TC labels, and enables the generation of label distributions even without prior assumptions on distribution types, thus effectively modeling the intra-rater ambiguity and improving the flexibility of the label distribution learning. Our RDL finally addresses the objective mismatch and distribution discrepancy problem with the proposed mean value regression and unimodal regularization, thus significantly improving the TC estimation. The extensive experiments on the BreastPathQ dataset prove that our proposed SLDL significantly improves the performance of existing state-of-the-art methods.  

%\appendix
\section{Conflict of Interest}
The authors declare no conflict of interest.
%{\color{black}The appendix A gives the comments on how different combinations of hyper-parameters will affect the final results. The appendix B gives the index quantification results on SV and CO. The appendix C gives the robustness evaluation for different {\color{black}backbone nework}s. The appendix D gives the evaluation on RV myocardium mass quantification in RVSC dataset and single LV area quantification in MICCAI 2018 challenge dataset. The appendix C gives the analysis of loss function property for the last output layer.}


\section{Acknowledgment}

\section{Funding information}
This work was supported by the National Natural Science Foundation of China under Grant 62272135, 62001144 and 62001141, and by Science and Technology Innovation Committee of Shenzhen Municipality under Grant  JCYJ20210324131800002 and RCBS20210609103820029.

\bibliographystyle{elsarticle-harv}\biboptions{authoryear}
\bibliography{reference/reference}

\end{document}